\documentclass[11pt]{article}
\PassOptionsToPackage{table}{xcolor}
\usepackage[preprint]{acl}
\usepackage{times,latexsym}
\usepackage[T1]{fontenc}
\usepackage[utf8]{inputenc}
\usepackage{microtype}
\usepackage{graphicx,amsmath,amssymb,amsthm,tabularx}
\usepackage{float}
\usepackage{url}
\usepackage{mathtools}
\definecolor{algkw}{HTML}{4960A2}
\definecolor{algcm}{HTML}{5A6577}
\definecolor{algnum}{HTML}{7A8699}
\definecolor{algstage}{HTML}{E8ECF8}
\definecolor{algrule}{HTML}{CCD4E0}
\definecolor{wincol}{HTML}{2E5827}
\definecolor{mutecol}{HTML}{5A6577}
\newcommand{\algkw}[1]{\textbf{\textcolor{algkw}{#1}}}
\newcommand{\algcm}[1]{\hfill{\scriptsize\textcolor{algcm}{$\triangleright$\;#1}}}
\newcommand{\algln}[1]{{\scriptsize\textcolor{algnum}{#1}}}
\newcommand{\algstagehdr}[1]{\multicolumn{2}{@{}>{\columncolor{algstage}[0pt][0pt]}l@{}}{\footnotesize\textbf{\textcolor{algkw}{\;#1}}}}
\newcommand{\sigwin}[2]{{\bfseries\boldmath\textcolor{wincol}{#1}}\,{\scriptsize\textcolor{mutecol}{#2}}}
\newcommand{\nonsig}[2]{\textcolor{mutecol}{#1\,{\scriptsize #2}}}

\floatstyle{ruled}
\newfloat{algorithm}{t}{loa}
\floatname{algorithm}{Algorithm}

\usepackage{booktabs,multirow,array}
\usepackage[table]{xcolor}
\usepackage[normalem]{ulem}

\definecolor{oursbg}{HTML}{EBF1F9}
\definecolor{groupbg}{HTML}{F4F6FA}
\definecolor{refgray}{HTML}{5A6577}
\definecolor{gaincolor}{HTML}{4960A2}
\definecolor{dropcolor}{HTML}{1C2838}

\newcommand{\thead}[1]{{\leavevmode\color{black}\bfseries\boldmath #1}}
\newcommand{\tabletitle}[1]{\textbf{#1}}
\newcommand{\venuecite}[2]{{\nocite{#1}\normalfont\scriptsize\mbox{\hyperlink{cite.#1}{\textcolor{darkblue}{(#2)}}}}}
\newcommand{\tabcite}[1]{{\normalfont\hypersetup{citecolor=darkblue}\citep{#1}}}
\newcommand{\theadcite}[2]{\begin{tabular}[c]{@{}c@{}}\thead{#1}\\[-1.5pt]{\scriptsize\tabcite{#2}}\end{tabular}}

\newcommand{\best}[1]{{\bfseries\boldmath #1}}
\newcommand{\second}[1]{\uline{#1}}
\DeclareRobustCommand{\rankkey}{\best{Best} and \second{second best}}

\newcommand{\refrow}{\color{refgray}}
\newcommand{\refval}[1]{\textcolor{refgray}{#1}}
\makeatletter
\newcommand{\tableband}[2]{%
  \rlap{\color{#1}\rule[\dimexpr-\dp\@arstrutbox-0.6pt\relax]{#2}%
    {\dimexpr\ht\@arstrutbox+\dp\@arstrutbox+1.2pt\relax}}\ignorespaces}
\makeatother
\newcommand{\oursrow}[1][\tablewidth]{\tableband{oursbg}{#1}}
\newcommand{\oursmethod}[1]{\textbf{#1}}
\newcommand{\oursname}{\oursmethod{\safeprox{}}~\textnormal{\scriptsize(Ours)}}
\newcommand{\summaryrow}{\tableband{groupbg}{\tablewidth}}

\newcommand{\tablewidth}{\linewidth}
\newcommand{\tabsetup}[1][1]{%
  \renewcommand{\tablewidth}{#1\linewidth}%
  \centering\small
  \setlength{\heavyrulewidth}{1.0pt}%
  \setlength{\lightrulewidth}{0.50pt}%
  \setlength{\cmidrulewidth}{0.40pt}%
  \setlength{\aboverulesep}{2.0pt}%
  \setlength{\belowrulesep}{2.2pt}%
  \renewcommand{\arraystretch}{1.14}%
  \setlength{\tabcolsep}{4.5pt}%
  \setlength{\extrarowheight}{0.8pt}%
  \compacttable
}
\newcommand{\compacttable}{%
  \footnotesize
  \setlength{\tabcolsep}{2.2pt}%
  \renewcommand{\arraystretch}{1.10}%
  \setlength{\extrarowheight}{0.5pt}%
}

\theoremstyle{definition}

\newtheorem{theorem}{Theorem}
\newtheorem{proposition}{Proposition}
\newtheorem{corollary}{Corollary}
\theoremstyle{remark}

\newcommand{\bip}{\texorpdfstring{\textsc{BIP}}{BIP}}

\newcommand{\safeprox}{\texorpdfstring{\textsc{SafeProj}}{SafeProj}}
\newcommand{\db}{D_{\mathrm B}}

\newcommand{\logit}{\operatorname{logit}}
\newcommand{\sg}{\operatorname{sg}}
\newcommand{\pos}[1]{[#1]_+}

\title{\safeprox{}: Gated Information Projection for Distilling\\
Rule-Consistent Verifiers}
\author{Xiang Chen$^{1,4,\dagger}$, Futao Su$^{2,4,\dagger}$, Kong Wang$^{3,\dagger}$,\\
\textbf{Jiayi Chen$^4$, TanLin Li$^4$, Mingchao Chen$^{4,*}$}\\
$^1$Tongji University \quad $^2$Shanghai Jiao Tong University \quad $^3$Hunan University\\
$^4$Xiaohongshu \\ {\small $^\dagger$These authors contributed equally. \quad $^*$Corresponding author}}
\begin{document}
\maketitle
\renewcommand{\topfraction}{0.9}
\renewcommand{\dbltopfraction}{0.9}
\renewcommand{\textfraction}{0.1}
\begin{abstract}
Distilling multi-rule teachers into single-pass verifiers enables low-latency content moderation and step-level mathematical verification without test-time rule queries.
However, existing methods face a dilemma: mimicking only the teacher's global verdict overlooks fine-grained rules, whereas rigidly aggregating rule checks amplifies noise and degrades calibration and accuracy.
We propose \textbf{\safeprox{}}, a risk-controlled distillation framework that decouples score reconciliation from distillation strength to compile structured rules into one pass.
First, label-free weighted Bernoulli information projection (\bip{}) reconciles the global verdict with conflicting checks under minimal divergence across \textsc{Single} (necessary condition), \textsc{OR} (any violation), and \textsc{AND} (all steps valid) rubrics.
Second, since noisy full projection can worsen student error even while improving teacher targets (risk reversal), a validation gate selects no, half, or full correction before training by balancing target gain against shift; these targets transfer directly to on-policy context distillation (OPCD) over student rationales.
Across hate speech, ad moderation, and mathematical verification, \safeprox{} cuts Brier error by $5.75\%$ over standard distillation ($9.2\%$ over rigid rules), raises mean AUROC by $2.9\%$ ($28/32$ significant wins), rejects $8.7\%$ more hidden reasoning errors, lowers OPCD error by $8.8\%$--$37.3\%$, and runs up to $3.2\times$ faster with $76.0\%$ less memory.
\end{abstract}

\section{Introduction}
Automated safety guardrails and mathematical process verifiers must evaluate inputs against explicit logical rubrics rather than isolated heuristics \citep{liu2024guard,lightman2024verify}.
Real-world verifiers enforce structured rubrics: a hateful meme requires targeting a protected trait (\textsc{Single}; Hateful Memes, HM; \citealp{kiela2021competition}), an e-commerce ad violates policy if \emph{any} of 24 rules fires (\textsc{OR}; EVADE-Bench, EVADE; \citealp{xu2025evade}), and a math derivation holds only if \emph{every} step is valid (\textsc{AND}; ProcessBench, where 521 of 1,700 correct-answer solutions hide flawed reasoning; \citealp{zheng2025processbench}).
Running multi-step chains or per-rule checks at test time is prohibitively slow \citep{thinkprm2025,rahman2026scaleprm}, motivating offline direct knowledge distillation (Direct-KD) into a compact student that scores inputs in \emph{one pass} with zero test-time rule queries.

\begin{figure}[!t]
\centering
\includegraphics[width=\linewidth]{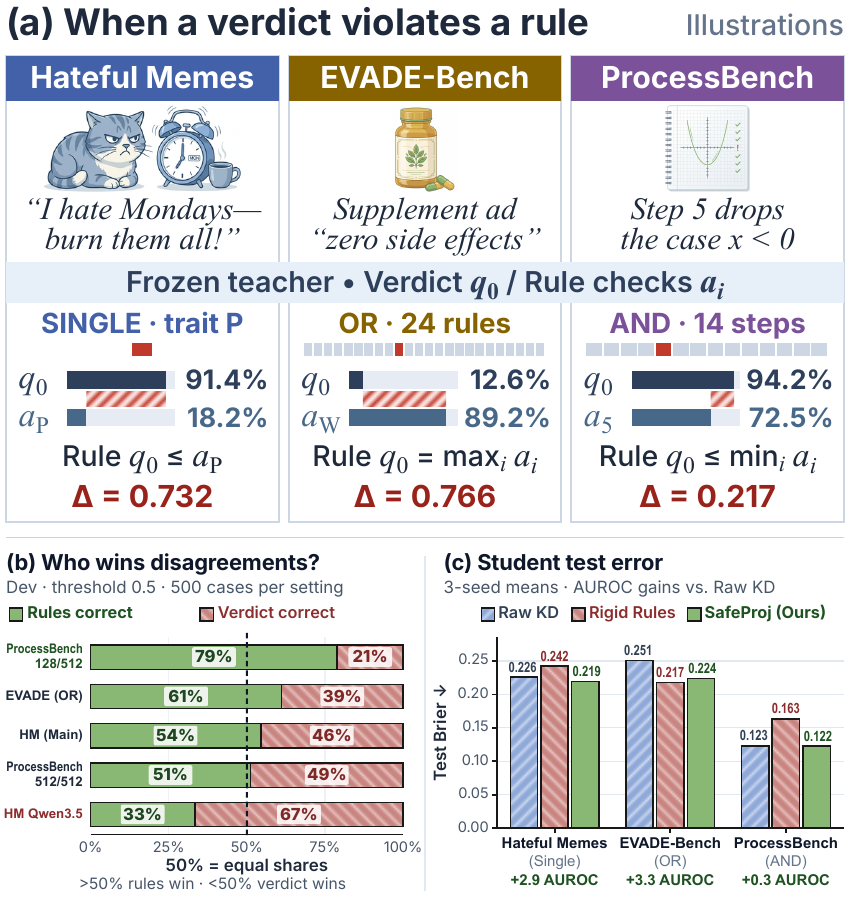}
\caption{\textbf{Verdict--rule conflicts and cross-rubric distillation.} \textbf{(a)} Illustrative conflicts. \textbf{(b)} Share of $0.5$-cutoff Dev disagreements ($n{=}500$ each). \textbf{(c)} Test Brier score and \safeprox{} AUROC gain over Raw KD (Table~\ref{tab:primary}).}
\label{fig:motivation}
\end{figure}

However, distilling rule-consistent verifiers exposes sharp teacher self-contradictions.
In Figure~\ref{fig:motivation}a, frozen teachers flag a benign meme as $91.4\%$ hateful despite an $18.2\%$ protected-trait score, dismiss an illicit ad at $12.6\%$ despite an $89.2\%$ violation, and pass a math solution at $94.2\%$ despite a $72.5\%$ Step~5 check.
Across five development (Dev) regimes, atomic checks overturn raw verdicts on $33\%$--$79\%$ of disagreements (Figure~\ref{fig:motivation}b).
Thus, verdict-only distillation (Raw KD; \citealp{stanton2021does}) misses violations and trails in area under the ROC curve (AUROC) on HM and EVADE, whereas rigid rule aggregation (Product-AND/Noisy-OR; \citealp{maron1997mil,lightman2024verify}) amplifies check noise and hurts calibration in Brier score (mean squared probability error) on HM ($0.2421$) and ProcessBench ($0.1632$; Figure~\ref{fig:motivation}c).

A deeper obstacle arises in mathematical verification under long verdict/step reasoning token budgets ($H/L{=}512/512$): enforcing full consistency lowers \emph{both} target Brier and imitation error on PRM800K Dev \citep{lightman2024verify}, yet \emph{raises} student Brier by $+0.0110$ (Figure~\ref{fig:risk_reversal}).
Echoing findings that closer teacher imitation need not minimize student risk \citep{stanton2021does,nagarajan2023deviations}, decomposing squared error shows that closer imitation weakens cancellation between student residuals and teacher errors---a \emph{risk reversal} provable even at the exact binary cross-entropy (BCE) optimum (Proposition~\ref{prop:reversal}).

To resolve both limitations, we propose \textbf{\safeprox{}} (\S\ref{sec:method}), which decouples label-free score reconciliation (\bip{}) from Dev-gated distillation strength ($\hat\rho{\in}\{0,0.5,1\}$) for both offline Direct-KD and on-policy context distillation (OPCD; \citealp{agarwal2024gkd,ye2026opcd}).
Our contributions are:
\begin{itemize}
\setlength{\itemsep}{1pt}\setlength{\parskip}{0pt}
\item \textbf{Weighted Bernoulli information projection (\bip{}, \S\ref{sec:saip}).} Minimizing weighted Bernoulli KL over verdicts and conflicting checks yields a label-free $O(m\log m)$ pool over $m$ checks across \textsc{Single}, \textsc{OR}, and \textsc{AND} (Proposition~\ref{prop:saip}).
\item \textbf{Risk-reversal theory and proximal gating (\S\ref{sec:student_risk}--\S\ref{sec:shrinkage}).} We prove closer imitation can harm an exact BCE-optimal student (Proposition~\ref{prop:reversal}), derive a minimum-movement Dev gate (Theorem~\ref{thm:prox}), and extend \bip{} to OPCD with KLTrust.
\item \textbf{Multi-rubric gains (\S\ref{sec:results}--\S\ref{sec:analysis}).} \safeprox{} achieves the best mean AUROC ($76.79$) and Brier ($0.1884$), wins $28/32$ Holm-adjusted tests, lifts conditional hidden-error AUROC ($A_{\mathrm{cond}}$; $+1.58$/$+0.78$, $p{=}0.0004$), blocks negative transfer ($p{=}0.006$), leads $3/3$ cross-family transfers, beats Vanilla OPCD on all tasks, and runs $1.2\times$--$3.2\times$ faster with up to $4.2\times$ less memory.
\end{itemize}

\section{Related Work}\label{sec:related}
\begin{figure*}[t]
\centering
\includegraphics[width=0.93\linewidth]{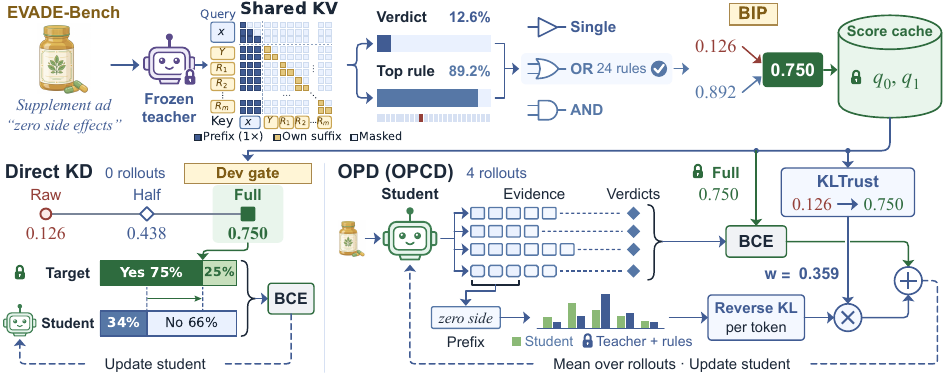}
\caption{\textbf{\safeprox{} on the Figure~\ref{fig:motivation}a ad.} \bip{} maps $(0.126,0.892)$ to $0.750$. Direct-KD uses the Dev gate. OPCD fixes Full for four rollouts with optional KLTrust ($w{=}0.359$, Appendix~\ref{app:invariants}).}
\label{fig:pipeline}
\end{figure*}

\paragraph{From multi-pass verification to single-pass distillation.}
Structured verifiers enforce multi-rule or multi-step criteria via step supervision \citep{lightman2024verify}, guardrail scorers \citep{kang2025r2guard}, test-time verification chains \citep{thinkprm2025}, or repeated critiques \citep{rahman2026scaleprm}.
Yet multi-pass checking is too costly for real-time moderation and Best-of-$N$ ranking (selecting the top-scored of $N$ generations), where verifiers also reward flawed trajectories with correct answers \citep{zhang2025lessons,yuan2026curing}.
We therefore compile offline checks into a single-pass verifier across \textsc{Single}, \textsc{OR}, and \textsc{AND}, evaluating ProcessBench's $A_{\mathrm{cond}}$ \citep{zheng2025processbench} to exclude answer and source shortcuts.

\paragraph{Joint constraint projection versus rigid overrides.}
Compiling checks into one pass requires reconciling conflicting teacher verdicts and atomic checks.
Prior neuro-symbolic work projects student outputs onto fixed rules \citep{hu2016harnessing}, reconciles belief sets \citep{kassner2021beliefbank,mitchell2022enhancing}, or adds structured layers \citep{ahmed2022semantic}, while guardrail work focuses on post-hoc calibration \citep{liu2024guard}.
In contrast, \bip{} adjusts \emph{both} teacher verdicts and active checks jointly via weighted Bernoulli information projection \citep{alghamdi2022projection}---order-constrained pooling for \textsc{AND} \citep{baek2026pooling} and exact branch reduction for \textsc{OR}---avoiding noise amplification and test-time queries.

\paragraph{Distillation fidelity, gating, and OPD.}
Even with consistent targets, soft-target distillation \citep{menon2021statistical,gu2024minillm} faces a fidelity paradox: closer imitation need not minimize student risk \citep{stanton2021does,nagarajan2023deviations}.
Recent verdict-only KD \citep{shin2026amid,jang2026veto} and OPD \citep{agarwal2024gkd,ye2026opcd} optimize matching losses without reconciling rules or gating strength.
\safeprox{} proves risk reversal via error-cancellation decomposition and decouples reconciliation (\bip{}) from strength gating (proximal Dev gate and OPCD/KLTrust).

\section{The \safeprox{} Framework}\label{sec:method}
As overviewed in Figure~\ref{fig:pipeline}, \safeprox{} decouples offline rule reconciliation (\S\ref{sec:problem}--\ref{sec:saip}) from pre-training strength gating (\S\ref{sec:student_risk}--\ref{sec:shrinkage}), supervising either Direct-KD or multi-rollout OPCD (\S\ref{sec:distill}).

\subsection{Logical Constraints and Feasible Set}\label{sec:problem}
For each input $x$, a frozen teacher $f_T$ prefills $x$ once and reuses its shared KV cache across causally isolated suffixes (Figure~\ref{fig:pipeline}) for one global verdict query and $m\ge1$ atomic rule or step checks (capped at $H$ and $L$ trace tokens on ProcessBench).
Let $\ell_{\mathrm{Yes}}$ and $\ell_{\mathrm{No}}$ denote the teacher's logits for the \texttt{Yes} and \texttt{No} answer tokens of a query.
Defining the logit margin $z=\ell_{\mathrm{Yes}}-\ell_{\mathrm{No}}\in\mathbb R$ ($z_Y$ for the verdict, $z_i$ for check $i\in\{1,\ldots,m\}$), we map logits to probabilities at temperature $T>0$ via the sigmoid $\sigma(v)=(1+e^{-v})^{-1}$:
\begin{equation}
q_0=\sigma(z_Y/T),\qquad a_i=\sigma(z_i/T),
\label{eq:scoring}
\end{equation}
yielding raw verdict $q_0\in(0,1)$ and check probabilities $a_i\in(0,1)$ for $i=1,\ldots,m$.

Because these queries run independently, raw scores $(q_0,a_1,\ldots,a_m)$ can contradict the task rubric; we therefore constrain revised probabilities $\mathbf r=(r_Y,r_1,\ldots,r_m)$ to the \textbf{feasible set} $\mathcal C\subseteq(0,1)^{m+1}$ in Table~\ref{tab:rubric_defs}.
Under necessary checks (\textsc{Single}, \textsc{AND}), $r_Y$ cannot exceed any required check; under sufficient violations (\textsc{OR}), we enforce the tight boundary $r_Y=\max_{1\le i\le m}r_i$.

\begin{table}[t]
\tabsetup\scriptsize\setlength{\tabcolsep}{1.6pt}\renewcommand{\arraystretch}{1.12}%
\begin{tabular*}{\linewidth}{@{\extracolsep{\fill}}l l c@{}}
\toprule
\thead{Rubric (Task)} & \thead{Check ($m$)} & \thead{Constraint ($\mathcal C$)} \\
\midrule
\textsc{Single} (HM) & Protected trait ($1$, $P$) & $r_Y \le r_P$ \\
\textsc{OR} (EVADE) & Policy rules ($24$) & $r_Y = \max_{1\le i\le m} r_i$ \\
\textsc{AND} (ProcessBench) & Reasoning steps ($m$) & $r_Y \le r_i\;(\forall\,1{\le}i{\le}m)$ \\
\bottomrule
\end{tabular*}
\caption{\tabletitle{Feasible set $\mathcal C$ for the three rubrics.}}
\label{tab:rubric_defs}
\end{table}

\subsection{Weighted Bernoulli Information Projection (\bip{})}\label{sec:saip}
\begin{figure*}[t]
\centering
\includegraphics[width=0.93\linewidth]{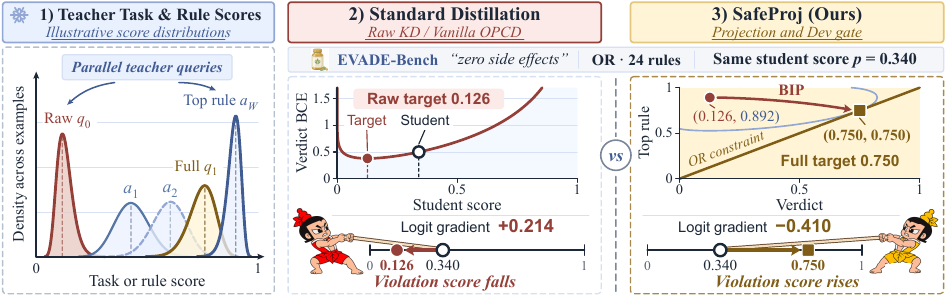}
\caption{\textbf{Gradient reversal under \safeprox{}.} At student score $p{=}0.340$ on the Figure~\ref{fig:motivation}a ad, Raw KD pulls the violation score down, whereas \bip{} projects onto the \textsc{OR} boundary and flips the logit gradient to raise it.}
\label{fig:mechanism}
\end{figure*}

When raw scores conflict (Figure~\ref{fig:motivation}a), replacing $q_0$ with a rigid override such as $\min_i a_i$ or $\prod_i a_i$ leaves noisy checks unadjusted and skews calibration.
Instead, \bip{} adjusts \emph{both} the verdict and the conflicting checks minimally under Bernoulli KL divergence, $\db(r\|q)=r\log\frac{r}{q}+(1-r)\log\frac{1-r}{1-q}$.
Assigning weight $\alpha\in(0,1)$ per check and $1-\alpha$ to the verdict, \bip{} solves
\begin{equation}
\min_{\mathbf r\in\mathcal C}\;(1-\alpha)\db(r_Y\|q_0)+\alpha\sum_{i=1}^{m}\db(r_i\|a_i).
\label{eq:projection}
\end{equation}

Let $\mathbf r^*=(r_Y^*,r_1^*,\ldots,r_m^*)$ solve Eq.~\eqref{eq:projection}.
Because $\partial_r\db(r\|q)=\logit(r)-\logit(q)$, where $\logit(t)=\log\frac{t}{1-t}$, KKT optimality yields a unique projected verdict $q_1=r_Y^*=\sigma(v(S)/T)$ that pools $z_Y$ only with the active conflicting checks $S=\{i\in\{1,\ldots,m\}:r_i^*=r_Y^*\}$ (with terminal ties):
\begin{equation}
v(S)=\frac{(1-\alpha)z_Y+\alpha\sum_{i\in S}z_i}{1-\alpha+\alpha|S|}.
\label{eq:pool}
\end{equation}
Consequently, inactive checks ($i\notin S$) remain untouched, $S$ is invariant to any $T>0$ under fixed tie-breaking, and on conflicts like Figure~\ref{fig:mechanism} the projected target flips the student's logit gradient toward the rule-consistent direction.
Finding $S$ takes $O(1)$ for \textsc{Single}, and a single sorted scan in $O(m\log m)$ for \textsc{AND} and \textsc{OR} (Algorithm~\ref{alg:saip}, Appendix~\ref{app:proofs}).

\begin{figure}[t]
\centering
\includegraphics[width=0.96\linewidth]{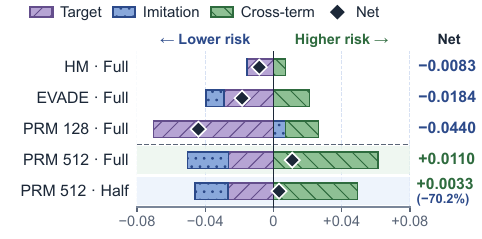}
\caption{\textbf{Risk reversal vs. Raw KD.} Eq.~\eqref{eq:student} on 500 Dev items per task. At PRM800K $512/512$, \safeprox{} (Half) cuts excess Brier by $70.2\%$.}
\label{fig:risk_reversal}
\end{figure}

\subsection{Risk Reversal in Distillation}\label{sec:student_risk}
Although \bip{} resolves teacher contradictions, full projection is not uniformly beneficial: on PRM800K Dev flips (Figure~\ref{fig:motivation}b), projected verdicts are correct $79\%$ of the time at $128/512$ but only $51\%$ at $512/512$, where full projection lowers target Brier yet raises student Brier (Figure~\ref{fig:risk_reversal}).

To explain this reversal, we interpolate linearly from Raw KD ($\rho=0$) to Full \bip{} ($\rho=1$):
\[
q_\rho=(1-\rho)q_0+\rho q_1,\qquad \rho\in[0,1].
\]
Let $p_\rho$ denote the resulting student prediction, $y$ the binary label, and $e_\rho=p_\rho-q_\rho$ the imitation residual. With target risk $R(\rho)=\mathbb E[(q_\rho-y)^2]$, expanding squared student error gives
\begin{equation}
\mathbb E[(p_\rho-y)^2]=\underbrace{R(\rho)}_{\text{target}}+\underbrace{\mathbb E[e_\rho^2]}_{\text{imitation}}+\underbrace{2\mathbb E[(q_\rho-y)e_\rho]}_{\text{interaction}}.
\label{eq:student}
\end{equation}

When $q_\rho-y$ and $e_\rho$ carry opposite signs, the interaction term provides partial error cancellation.
As Figure~\ref{fig:risk_reversal} confirms, full projection at $512/512$ weakens this cancellation by more than the combined drop in target and imitation error---a reversal that can occur even at the exact BCE training optimum (Appendix~\ref{app:student_risk}), necessitating explicit control over $\rho$.

\begin{table*}[t]
\tabsetup\renewcommand{\arraystretch}{1.07}
\scriptsize\setlength{\tabcolsep}{0.7pt}%
\begin{tabular*}{\linewidth}{@{\extracolsep{\fill}}l cccc!{\hspace{1.8pt}}cccc!{\hspace{1.8pt}}cccc!{\hspace{1.8pt}}cccc@{}}
\toprule
\multicolumn{1}{c}{\multirow{3.0}{*}{\thead{Method}}} & \multicolumn{4}{c}{\theadcite{Hateful Memes (seen)}{kiela2021competition}} & \multicolumn{4}{c}{\theadcite{Hateful Memes (unseen)}{kiela2021competition}} & \multicolumn{4}{c}{\theadcite{EVADE-Bench}{xu2025evade}} & \multicolumn{4}{c}{\theadcite{ProcessBench $512/512$}{zheng2025processbench}} \\
\cmidrule(lr){2-5}\cmidrule(lr){6-9}\cmidrule(lr){10-13}\cmidrule(lr){14-17}
& \thead{AUC} & \thead{Acc} & \thead{F1} & \thead{Brier} & \thead{AUC} & \thead{Acc} & \thead{F1} & \thead{Brier} & \thead{AUC} & \thead{Acc} & \thead{F1} & \thead{Brier} & \thead{AUC} & \thead{Acc} & \thead{F1} & \thead{Brier} \\
\midrule
\refrow \refval{Frozen teacher (8B)} & \refval{72.54} & \refval{65.50} & \refval{65.27} & \refval{0.3042} & \refval{73.79} & \refval{68.05} & \refval{65.71} & \refval{0.2875} & \refval{65.89} & \refval{64.75} & \refval{58.48} & \refval{0.2781} & \refval{95.97} & \refval{90.03} & \refval{88.79} & \refval{0.1050} \\
\refrow \refval{Zero-shot student} & \refval{63.88} & \refval{60.20} & \refval{60.07} & \refval{0.3065} & \refval{64.90} & \refval{62.15} & \refval{60.25} & \refval{0.2827} & \refval{58.97} & \refval{57.00} & \refval{52.65} & \refval{0.4555} & \refval{88.30} & \refval{81.65} & \refval{78.75} & \refval{0.1594} \\
\midrule
Raw KD\,\venuecite{stanton2021does}{NeurIPS~2021} & 72.58 & 65.17 & 65.14 & \second{0.2259} & 73.95 & 67.17 & 65.43 & 0.2125 & 60.03 & 63.52 & 55.05 & 0.2508 & 91.25 & 83.93 & 82.60 & 0.1230 \\
AMiD\,\venuecite{shin2026amid}{ICLR~2026} & 72.60 & 65.77 & 65.70 & 0.3086 & 73.80 & 67.57 & 65.76 & 0.2932 & 60.53 & 64.88 & 55.69 & 0.3326 & 89.20 & 82.67 & 81.10 & 0.1452 \\
CSD\,\venuecite{kim2026csd}{ICLR~2026} & 72.64 & 65.47 & 65.43 & 0.3080 & 74.05 & 67.52 & 65.88 & 0.2894 & 60.85 & 63.95 & 55.44 & 0.3329 & 91.23 & 84.29 & 82.41 & 0.1286 \\
AED\,\venuecite{li2026aed}{arXiv~2026} & 72.03 & 64.87 & 64.75 & 0.2756 & 73.67 & 67.92 & 66.12 & 0.2541 & 61.12 & 62.60 & 55.43 & 0.3257 & 90.24 & 84.26 & 82.72 & 0.1336 \\
Veto Raw\,\venuecite{jang2026veto}{ACL~Findings~2026} & 72.88 & 65.40 & 65.36 & 0.2268 & 74.18 & 67.61 & 65.90 & 0.2136 & 60.27 & 63.78 & 55.48 & 0.2616 & \best{91.77} & 84.23 & \second{82.91} & \best{0.1119} \\
\midrule
R$^2$-Guard\,\venuecite{kang2025r2guard}{ICLR~2025} & 72.88 & 65.10 & 65.02 & 0.2379 & 74.18 & 67.19 & 65.32 & 0.2162 & 60.11 & \best{65.55} & 55.69 & 0.2461 & \second{91.59} & \best{84.53} & 82.60 & \second{0.1176} \\
AND\,\venuecite{lightman2024verify}{ICLR~2024} / OR\,\venuecite{maron1997mil}{NIPS~1997} & \second{73.62} & \second{65.93} & \second{65.83} & 0.2421 & \second{74.99} & \second{68.82} & \second{67.01} & \second{0.2098} & \best{64.52} & \second{64.93} & \second{56.57} & \best{0.2174} & 89.97 & 82.35 & 80.24 & 0.1632 \\
\bip{} (Full, $\rho{=}1$) & \best{75.52} & \best{67.23} & \best{66.97} & \best{0.2190} & \best{76.09} & \best{69.97} & \best{68.34} & \best{0.1980} & \second{63.32} & 64.52 & \best{56.60} & \second{0.2238} & 90.88 & 83.79 & 81.66 & 0.1297 \\
\oursrow \oursname & \best{75.52} & \best{67.23} & \best{66.97} & \best{0.2190} & \best{76.09} & \best{69.97} & \best{68.34} & \best{0.1980} & \second{63.32} & 64.52 & \best{56.60} & \second{0.2238} & 91.54 & \second{84.33} & \best{82.97} & 0.1224 \\
\bottomrule
\end{tabular*}

\caption{\tabletitle{Single-pass verification.} \rankkey{} mark distinct three-seed means (AUC = AUROC; Acc = accuracy; Acc/F1 at Dev macro-F1 thresholds $t^*$). \safeprox{} picks Full on HM/EVADE and Half on ProcessBench; AND/OR is Product-AND (HM, ProcessBench) or Noisy-OR (EVADE).}
\label{tab:primary}
\end{table*}

\subsection{Proximal Gating}\label{sec:shrinkage}
Because the imitation residual $e_\rho$ is unobserved prior to training, we select one strength per teacher, task, and budget on labeled Dev data. Let $R_0=R(0)$, $R_1=R(1)$, and $D=\mathbb E[(q_1-q_0)^2]$. To curb excess target movement, we trade a fraction $\rho$ of the observed Dev gain against the mean squared shift $D\rho^2$:
\begin{equation}
J_{\mathrm{safe}}(\rho)=R_0-\rho(R_0-R_1)+\tfrac12 D\rho^2.
\label{eq:prox_main}
\end{equation}
For $D>0$, minimizing Eq.~\eqref{eq:prox_main} over $[0,1]$ yields
\[
\rho^*_{\mathrm{prox}}=\operatorname{clip}\!\left(\frac{R_0-R_1}{D},0,1\right),
\]
which scales strength by the target gain per unit of squared shift; if $R_1\ge R_0$ or $D=0$, the gate abstains and retains $q_0$.
To stabilize selection against finite-Dev noise, we round $\rho^*_{\mathrm{prox}}$ to the nearest tier in $\{0,0.5,1\}$ (Raw, Half, Full), breaking ties upward; with both endpoints fixed, $0.5$ minimizes worst-case rounding error (Appendix~\ref{app:proximal}).

\subsection{Offline and On-Policy Distillation}\label{sec:distill}
In offline Direct-KD, the student logit $s_\theta(x)$ fits the gated target $q_{\mathrm{safe}}=q_{\hat\rho}$ via binary cross-entropy:
\begin{equation}
\mathcal L_{\mathrm{KD}}=\mathbb E_{\mathrm{train}}\!\left[\mathrm{BCE}(\sigma(s_\theta(x)),q_{\mathrm{safe}}(x))\right],
\label{eq:kd}
\end{equation}
requiring only a single forward pass and zero rule queries at inference.

In online OPCD \citep{ye2026opcd}, we fix $q_1$ across $K=4$ student rollouts per input $x$ (Figure~\ref{fig:pipeline}, right). For rollout $k$, let $p_k$ be its verdict probability and $d_k$ the mean token-level reverse KL from student to teacher on its rationale prefixes. With task weights $a,b$, the per-input objective is
\begin{equation}
\mathcal L_{\mathrm{OPCD}}{=}\tfrac1K\textstyle\sum_{k=1}^K
\big[a\,\mathrm{BCE}(p_k,q_1)+b\,w\,d_k\big].
\label{eq:opcd_main}
\end{equation}
By default $w=1$; when rationales still defend the unprojected verdict, KLTrust downweights only their KL term in proportion to the verdict shift (Appendix~\ref{app:invariants}):
\[
w=\exp[-\db(q_1\|q_0)].
\]

\section{Experiments}\label{sec:experiments}\label{sec:results}

\subsection{Experimental Setup}
We evaluate \safeprox{} on three tasks spanning distinct rubrics (Table~\ref{tab:rubric_defs}). In Hateful Memes (HM; \citealp{kiela2021competition}), hate requires targeting a protected trait (\textsc{Single}), whereas EVADE-Bench (EVADE; \citealp{xu2025evade}) flags an ad if any of 24 rules fires (\textsc{OR}). For both visual tasks, we distill Qwen3-VL-8B into Qwen3-VL-2B \citep{bai2025qwen3vl} at $T=4$ with check weights $0.85$ and $0.75$. For mathematical verification (\textsc{AND}), Qwen3-8B \citep{yang2025qwen3} scores PRM800K solutions \citep{lightman2024verify} at $T=3$ and $\alpha=0.75$ under varying verdict/step budgets $H/L$ (Appendix~\ref{app:math_protocol}), evaluated on ProcessBench \citep{zheng2025processbench} and 391 held-out MATH problems (MATH-391; \citealp{hendrycks2021math}).

Within each task, all methods share the same student backbone and training inputs. Among verdict-only baselines that omit check scores, Raw KD \citep{stanton2021does} trains directly on $q_0$, alongside four alternatives: $\alpha$-Mixture Distillation (AMiD; \citealp{shin2026amid}), Concrete Score Distillation (CSD; \citealp{kim2026csd}), Adaptive Entropy Distillation (AED; \citealp{li2026aed}), and Veto Raw \citep{jang2026veto}, which blends teacher and student logits. Among check-aware baselines, we compare logit-level evidence addition (R$^2$-Guard; \citealp{kang2025r2guard}) and probability aggregation via Product-AND \citep{lightman2024verify} or Noisy-OR \citep{maron1997mil} against Full \bip{} prior to gating (Appendix~\ref{app:baselines}).

For gated runs, we select a single scalar tier $\hat\rho$ before training on 500 labeled development (Dev) examples per task---avoiding full training-set annotation---while the active check set $S$ is invariant to $T{>}0$ (Proposition~\ref{prop:saip}) and $J_{\mathrm{safe}}$ forms broad, flat basins over $(\alpha,T)$ (Figure~\ref{fig:heatmap}). All results average three LoRA runs \citep{hu2022lora} (seeds 41--43, rank 64, scale 128). We measure probability accuracy via Brier score and expected calibration error (ECE), ranking via AUROC and average precision (AP), and classification accuracy and macro-F1 at the Dev threshold $t^*$ maximizing class-averaged F1. Confidence intervals (CIs) use 10,000 paired bootstrap draws clustered by problem or image, with Holm--Bonferroni correction for multiple tests (Appendices~\ref{app:extended}--\ref{app:decisions}).

\begin{table*}[t]
\tabsetup\renewcommand{\arraystretch}{1.10}
\scriptsize\setlength{\tabcolsep}{1.0pt}%
\begin{tabular*}{\linewidth}{@{\extracolsep{\fill}}l cccc cccc cccc c@{}}
\toprule
\thead{Test set} & \multicolumn{4}{c}{\thead{Raw KD ($\rho{=}0$)}\,\venuecite{stanton2021does}{NeurIPS~2021}} & \multicolumn{4}{c}{\thead{Half ($\rho{=}0.5$)}} & \multicolumn{4}{c}{\thead{Full \bip{} ($\rho{=}1$)}} & \thead{\safeprox{}} \\
\cmidrule(lr){2-5}\cmidrule(lr){6-9}\cmidrule(lr){10-13}\cmidrule(lr){14-14}
\summaryrow \thead{All examples} & \thead{AUC} & \thead{Acc} & \thead{F1} & \thead{Brier} & \thead{AUC} & \thead{Acc} & \thead{F1} & \thead{Brier} & \thead{AUC} & \thead{Acc} & \thead{F1} & \thead{Brier} & \thead{$\hat{\rho}$} \\
\midrule
Hateful Memes (seen) & 72.58 & 65.17 & 65.14 & 0.2259 & \second{74.11} & \second{66.50} & \second{66.46} & \best{0.2189} & \best{75.52} & \best{67.23} & \best{66.97} & \second{0.2190} & $1$ \\
EVADE-Bench & 60.03 & 63.52 & 55.05 & 0.2508 & \second{61.98} & \best{64.75} & \second{56.35} & \second{0.2346} & \best{63.32} & \second{64.52} & \best{56.60} & \best{0.2238} & $1$ \\
ProcessBench $128/128$ & 89.77 & \best{83.20} & \best{81.19} & 0.1697 & \best{89.94} & \second{82.90} & \second{80.73} & \second{0.1535} & \second{89.93} & 82.48 & 80.25 & \best{0.1428} & $1$ \\
ProcessBench $512/512$ & \second{91.25} & \second{83.93} & \second{82.60} & \second{0.1230} & \best{91.54} & \best{84.33} & \best{82.97} & \best{0.1224} & 90.88 & 83.79 & 81.66 & 0.1297 & $0.5$ \\
\midrule
\summaryrow \thead{Correct final answers} & \thead{$A_{\mathrm{cond}}$} & \thead{$A_{\mathrm{excl}}$} & \thead{Reject} & \thead{Retain} & \thead{$A_{\mathrm{cond}}$} & \thead{$A_{\mathrm{excl}}$} & \thead{Reject} & \thead{Retain} & \thead{$A_{\mathrm{cond}}$} & \thead{$A_{\mathrm{excl}}$} & \thead{Reject} & \thead{Retain} & \thead{$\Delta A_{\mathrm{cond}}$} \\
\midrule
ProcessBench $128/128$ & 87.54 & 87.58 & \best{62.38} & 92.11 & \second{88.33} & \second{88.33} & \second{61.36} & \second{92.68} & \best{89.12} & \best{89.08} & 56.56 & \best{94.49} & $+1.58$ \\
ProcessBench $512/512$ & 88.01 & 88.01 & 44.79 & \best{96.47} & \best{88.79} & \best{88.76} & \second{48.69} & \second{96.32} & \second{88.53} & \second{88.45} & \best{52.85} & 95.59 & $+0.78$ \\
\bottomrule
\end{tabular*}

\caption{\tabletitle{Projection strength and hidden errors.} Top: the final column gives the Dev choice. Bottom: conditional AUROC $A_{\mathrm{cond}}$ compares correct answers within each source. $A_{\mathrm{excl}}$ excludes problems shared with training. Reject and Retain are rates for flawed and valid solutions at $t_{90}$ (Section~\ref{sec:hidden_errors}). $\Delta$ compares \safeprox{} with Raw KD. \rankkey{} mark distinct three-seed means.}

\label{tab:ablations}
\end{table*}

\begin{figure*}[t]
\centering
\includegraphics[width=0.96\linewidth]{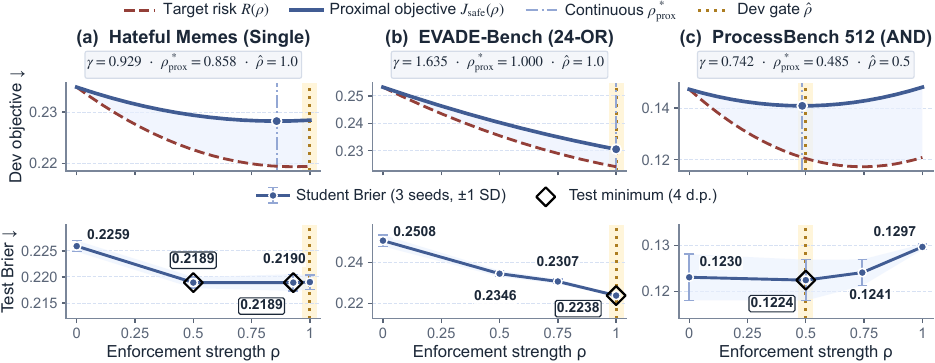}
\caption{\textbf{From Dev selection to student performance.} Top: $\gamma$ minimizes the unconstrained target risk, $\rho^*_{\mathrm{prox}}$ minimizes the proximal objective on $[0,1]$, and $\hat\rho$ is the rounded choice. Bottom: test Brier over three seeds. Gold lines mark Dev-selected gates. Open diamonds mark test minima at four decimals and play no role in selection.}

\label{fig:gate_sensitivity}
\end{figure*}

\subsection{Joint Projection Across Rubrics}\label{sec:direct_results}
Across the three equally weighted tasks (Table~\ref{tab:mean_summary}), \safeprox{} resolves the verdict-only versus rigid-rule dilemma on every metric---lifting mean AUROC by $2.9\%$ ($74.62{\to}76.79$) and cutting Brier by $5.75\%$ over Raw KD ($0.1999{\to}0.1884$; $-9.2\%$ vs.\ rigid AND/OR), with $28/32$ Holm-significant wins against the four verdict-only baselines.
The contrast is sharpest on EVADE (Table~\ref{tab:primary}): because verdict-only losses preserve the teacher's low raw target ($q_0{=}0.126$, Figure~\ref{fig:motivation}a), all four worsen Brier ($0.2616$--$0.3329$ vs.\ $0.2508$), whereas incorporating the flagged rule reverses the logit gradient (Figure~\ref{fig:mechanism}) and cuts Brier to $0.2174$ (Noisy-OR) and $0.2238$ (Full \bip{}).

Heuristic rule aggregators, however, fail to transfer across rubrics.
While Noisy-OR fits EVADE's \textsc{OR} constraint, Product-AND multiplies every step score and thus penalizes long chains even when each step is rated highly, inflating ProcessBench Brier to $0.1632$ vs.\ $0.1297$ for Full \bip{} (Table~\ref{tab:primary}).
Because \bip{} pools only active conflicting checks (Eq.~\eqref{eq:pool}), steps above the projected verdict leave it unchanged; on HM (\textsc{Single}), the same mechanism tempers overconfident hate scores when the protected-trait check is weak, lifting AUROC ($75.52$/$76.09$ vs.\ $72.58$/$73.95$) and calibration across seen/unseen splits (Figure~\ref{fig:reliability}).
Yet Full \bip{} still trails \safeprox{} in mean Brier ($0.1908$ vs.\ $0.1884$; Table~\ref{tab:mean_summary}), showing that unconditional full projection can over-correct.

\begin{table}[t]
\tabsetup\scriptsize\setlength{\tabcolsep}{1.1pt}\renewcommand{\arraystretch}{1.10}
\begin{tabular*}{\linewidth}{@{\extracolsep{\fill}}l cccc@{}}
\toprule
\thead{Single-Pass Student} & \thead{AUC$\uparrow$} & \thead{Brier$\downarrow$} & \thead{AP$\uparrow$} & \thead{F1$_{t^*}$$\uparrow$} \\
\midrule
Raw KD\,\venuecite{stanton2021does}{NeurIPS~2021} & 74.62 & 0.1999 & 78.93 & 67.60 \\
AMiD\,\venuecite{shin2026amid}{ICLR~2026} & 74.11 & 0.2621 & 77.91 & 67.50 \\
CSD\,\venuecite{kim2026csd}{ICLR~2026} & 74.90 & 0.2565 & 78.93 & 67.76 \\
AED\,\venuecite{li2026aed}{arXiv~2026} & 74.46 & 0.2450 & 78.47 & 67.63 \\
Veto Raw\,\venuecite{jang2026veto}{ACL~Findings~2026} & 74.97 & 0.2001 & 79.19 & 67.92 \\
\midrule
R$^2$-Guard\,\venuecite{kang2025r2guard}{ICLR~2025} & 74.86 & 0.2006 & 78.99 & 67.77 \\
AND / OR & 76.04 & 0.2076 & 79.49 & 67.55 \\
\bip{} (Full, $\rho{=}1$) & \second{76.57} & \second{0.1908} & \second{80.39} & \second{68.41} \\
\oursrow \oursname{} & \best{76.79} & \best{0.1884} & \best{80.73} & \best{68.85} \\
\midrule
\multicolumn{5}{@{}l}{\summaryrow\textbf{\textcolor{wincol}{28/32 Holm wins}} ($p{<}0.05$) vs.\ AMiD/CSD/AED/Veto Raw (8, 8, 8, 4)} \\
\bottomrule
\end{tabular*}
\caption{\tabletitle{Three-task equal-weighted means} (HM seen, EVADE, ProcessBench $512/512$; three seeds). Holm-adjusted tests compare AUROC and Brier against four verdict-only baselines on four splits (Table~\ref{tab:holm_full}).}

\label{tab:mean_summary}
\end{table}

\subsection{Adapting Projection Strength}\label{sec:strength}
Table~\ref{tab:ablations} (top) confirms that optimal projection strength shifts with teacher reasoning budget on ProcessBench: Full \bip{} minimizes Brier at $128/128$ ($0.1428$ vs.\ $0.1535$ Half and $0.1697$ Raw), whereas at $512/512$ Full degrades ($0.1297$) and Half becomes best ($0.1224$).
Applying the error decomposition of Eq.~\eqref{eq:student} (Figure~\ref{fig:risk_reversal}) pinpoints the cause: although Full lowers both target and imitation error at $512/512$, it weakens their error cancellation by more than those combined gains.

\begin{table*}[t]
\tabsetup\renewcommand{\arraystretch}{1.12}
\scriptsize\setlength{\tabcolsep}{1.6pt}%
\begin{tabular*}{\linewidth}{@{\extracolsep{\fill}}lccc ccc cc@{}}
\toprule
\multicolumn{1}{c}{\multirow{3.0}{*}{\thead{Method}}} & \multicolumn{3}{c}{\theadcite{InternVL3-8B$\to$2B}{chen2024internvl}} & \multicolumn{3}{c}{\theadcite{Qwen2.5-VL-7B$\to$3B}{bai2025qwen25vl}} & \multicolumn{2}{c}{\theadcite{Llama-3.1-8B$\to$3.2-3B}{grattafiori2024llama}} \\
\cmidrule(lr){2-4}\cmidrule(lr){5-7}\cmidrule(lr){8-9}
& \thead{AUROC$\uparrow$} & \thead{Brier$\downarrow$} & \thead{Platt$\downarrow$} & \thead{AUROC$\uparrow$} & \thead{Brier$\downarrow$} & \thead{Platt$\downarrow$} & \thead{AUROC$\uparrow$} & \thead{Brier$\downarrow$} \\
\midrule
\refrow \refval{Frozen teacher} & \refval{61.80} & \refval{0.2639} & \refval{0.1998} & \refval{64.63} & \refval{0.3762} & \refval{0.1926} & \refval{76.34} & \refval{0.1985} \\
\refrow \refval{Zero-shot student} & \refval{61.07} & \refval{0.2331} & \refval{0.1964} & \refval{59.06} & \refval{0.2021} & \refval{0.1973} & \refval{66.75} & \refval{0.2369} \\
\midrule
Raw KD\,\venuecite{stanton2021does}{NeurIPS~2021} & 56.89 & 0.2184 & 0.1987 & 61.83 & 0.3112 & 0.1927 & 74.39 & 0.3301 \\
R$^2$-Guard\,\venuecite{kang2025r2guard}{ICLR~2025} & 56.41 & \second{0.2116} & 0.1994 & 62.78 & \second{0.2118} & 0.1927 & \second{76.31} & \best{0.1840} \\
Veto Raw\,\venuecite{jang2026veto}{ACL~Findings~2026} / MinStep\,\venuecite{lightman2024verify}{ICLR~2024} & 56.02 & 0.2273 & \second{0.1980} & 45.44 & 0.7267 & 0.1986 & 75.05 & 0.2141 \\
Noisy-OR\,\venuecite{maron1997mil}{NIPS~1997} / Product-AND\,\venuecite{lightman2024verify}{ICLR~2024} & \second{58.82} & 0.2525 & 0.1996 & \second{64.78} & \best{0.1921} & \best{0.1908} & 72.87 & 0.2990 \\
\oursrow \textbf{\bip{} (Full)} & \best{59.87} & \best{0.2018} & \best{0.1966} & \best{64.82} & 0.2600 & \second{0.1909} & \best{77.03} & \second{0.1953} \\
\bottomrule
\end{tabular*}

\caption{\tabletitle{Cross-model transfer (three seeds).} EVADE (\textsc{OR}) uses Dev-selected Full; Llama uses fixed Full on ProcessBench $128/128$ (\textsc{AND}). Platt denotes Brier after logistic recalibration; MinStep uses $\min_i a_i$; slashes split EVADE/ProcessBench baselines.}

\label{tab:transfer}
\end{table*}

Because the gate must choose $\hat{\rho}$ before observing student residuals, Eq.~\eqref{eq:prox_main} penalizes squared projection displacement $D\rho^2$.
Consequently, the larger displacement at $512/512$ pulls the proximal minimum $\rho^*_{\mathrm{prox}}$ toward Half, matching the empirical test optimum (Figure~\ref{fig:gate_sensitivity}c).
The same rule adapts across all other regimes: strong target gains on EVADE select Full (Figure~\ref{fig:gate_sensitivity}b), HM levels off between Half and Full (Figure~\ref{fig:gate_sensitivity}a), and switching the HM teacher to Qwen2.5-VL causes projection to raise Dev risk, prompting the gate to abstain and retain Raw---which proves optimal on both test splits ($0.2359$/$0.2074$ Brier; Table~\ref{tab:neg_transfer_hm}).

\begin{table}[t]
\tabsetup\scriptsize\setlength{\tabcolsep}{1.6pt}\renewcommand{\arraystretch}{1.10}
\begin{tabular*}{\linewidth}{@{\extracolsep{\fill}}l cc cc@{}}
\toprule
\multirow{2.2}{*}{\thead{Qwen2.5-VL-7B$\to$3B (HM)}} & \multicolumn{2}{c}{\thead{Seen}} & \multicolumn{2}{c}{\thead{Unseen}} \\
\cmidrule(lr){2-3}\cmidrule(l){4-5}
& \thead{Brier$\downarrow$} & \thead{ECE$\downarrow$} & \thead{Brier$\downarrow$} & \thead{ECE$\downarrow$} \\
\midrule
\oursrow \oursname{} ($\hat\rho{=}0$, Raw) & \best{0.2359} & \best{0.1564} & \best{0.2074} & \best{0.0930} \\
\bip{} Half ($\rho{=}0.5$, ungated) & \second{0.2394} & \second{0.1680} & \second{0.2093} & \second{0.1023} \\
\bip{} Full ($\rho{=}1.0$, ungated) & 0.2436 & 0.1760 & 0.2116 & 0.1101 \\
\bottomrule
\end{tabular*}
\caption{\tabletitle{Retaining Raw on Hateful Memes (three seeds).} Raw vs.\ Half or Full gives Holm $p{=}0.006$ per split ($0.012$ pooled).}

\label{tab:neg_transfer_hm}
\end{table}

Thus, adaptive gating beats every fixed tier in mean Brier (Appendix~\ref{app:fixed_policies}); although unpenalized Dev minimization happens to pick the same rounded tiers on our 500-item splits (Table~\ref{tab:gate16}), proximal regularization serves as a finite-Dev variance safeguard that cuts bootstrap tier switches and lowers continuous-weight Brier (Appendix~\ref{app:continuous}).

\subsection{Detecting Hidden Reasoning Errors}\label{sec:hidden_errors}
Because overall AUROC can still reward shortcuts on final-answer correctness or source base rates, we next isolate ProcessBench solutions with correct final answers---where every error is a hidden intermediate flaw---and compute within-source conditional AUROC weighted by each source's share of hidden errors ($A_{\mathrm{cond}}$; \citealp{inacio2022roc}), ensuring that answer-only or source-only scores tie every pair (Appendix~\ref{app:answer_control}).

Under this stricter lens (Table~\ref{tab:ablations}, bottom), configurations that appear equivalent overall diverge cleanly: at $128/128$, Full and Half tie in overall AUROC ($89.93$ vs.\ $89.94$), yet Full raises $A_{\mathrm{cond}}$ to $89.12$ ($+1.58$ over Raw KD).
At $512/512$, Half leads both overall AUROC ($91.54$) and $A_{\mathrm{cond}}$ ($88.79$, $+0.78$ over Raw).
Thus, in both budgets the Dev gate identifies the strongest conditional ranker using only target Brier and displacement, and these gains persist after excluding training-overlap problems ($A_{\mathrm{excl}}$; Table~\ref{tab:conditional_tests}).
Setting each student's threshold $t_{90}$ to retain at least $90\%$ of valid Dev solutions confirms the deployment payoff: at $512/512$, Half rejects $8.7\%$ more flawed test solutions than Raw KD ($48.69\%$ vs.\ $44.79\%$) while keeping valid retention virtually unchanged ($96.32\%$ vs.\ $96.47\%$).

\section{Generalization, On-Policy Distillation, and Efficiency}\label{sec:analysis}
\begin{figure*}[!t]
\centering
\includegraphics[width=\linewidth]{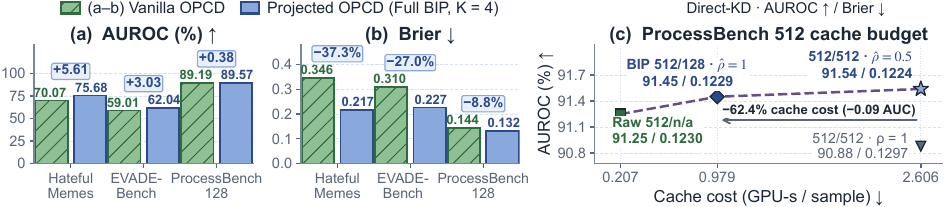}
\caption{\textbf{OPCD and caching.} (a--b) Vanilla vs. projected OPCD over three seeds. (c) On ProcessBench at $H{=}512$, shortening checks to $L{=}128$ cuts cache time by $62.4\%$ at a cost of $0.09$ AUROC points.}

\label{fig:cost}
\end{figure*}

\subsection{Cross-Model and Out-of-Domain Transfer}\label{sec:transfer_results}
To ensure \bip{}'s ranking gains generalize across model families, we repeat EVADE with InternVL3 \citep{chen2024internvl} and Qwen2.5-VL \citep{bai2025qwen25vl}, and ProcessBench ($128/128$) with Llama \citep{grattafiori2024llama}.
Across all three pairs (Table~\ref{tab:transfer}), Full \bip{} leads every distilled student in AUROC ($59.87$, $64.82$, $77.03$), even surpassing frozen Qwen2.5-VL ($64.63$) and Llama ($76.34$) teachers.
Because stronger ranking does not guarantee calibration, Noisy-OR achieves lower raw Brier on Qwen2.5-VL ($0.1921$ vs.\ $0.2600$); however, Platt scaling nearly erases this gap ($0.1908$ vs.\ $0.1909$), while Full keeps its Brier lead on InternVL3 both before ($0.2018$) and after ($0.1966$) recalibration.

Holding the math verifier fixed on the 391 held-out MATH-391 problems reproduces the ProcessBench $512/512$ ordering: \safeprox{} (Half) reaches $0.1253$ Brier and $93.20$ AUROC---beating both Raw KD ($0.1339$) and ungated Full ($0.1318$)---and lifts best-of-8 answer accuracy to $62.66\%$ over Full ($60.87\%$; Appendix~\ref{app:ood}).

\subsection{On-Policy Context Distillation}\label{sec:opcd_results}
Beyond offline Direct-KD, we test whether projected verdicts carry over to on-policy context distillation (OPCD; \citealp{ye2026opcd}), where the student generates multiple candidate rationales per input.
Because the underlying violation status is invariant across rollouts, Eq.~\eqref{eq:opcd_main} supervises each rationale along its own prefix while sharing one projected verdict across rollouts (Figure~\ref{fig:pipeline}, right).
Consequently, projected OPCD improves AUROC and cuts Brier error by $8.8\%$--$37.3\%$ over Vanilla OPCD across all three tasks (Figure~\ref{fig:cost}a--b).
Moreover, because a student rationale can still defend the teacher's unprojected verdict, downweighting rationale KL as the two verdicts diverge (KLTrust; Appendix~\ref{app:invariants}) further lifts EVADE AUROC ($62.94{\to}63.28$) and cuts Brier ($0.2116{\to}0.2062$).

\begin{table}[t]
\tabsetup\scriptsize\setlength{\tabcolsep}{0.9pt}\renewcommand{\arraystretch}{1.12}
\begin{tabular*}{\linewidth}{@{\extracolsep{\fill}}lc cc cc@{}}
\toprule
\multicolumn{1}{c}{\multirow{2.0}{*}{\thead{Task}}} & \multicolumn{1}{c}{\multirow{2.0}{*}{\thead{Model}}} & \multicolumn{2}{c}{\thead{Latency (ms)}} & \multicolumn{1}{c}{\multirow{2.0}{*}{\thead{GB$\downarrow$}}} & \multicolumn{1}{c}{\multirow{2.0}{*}{\thead{Speed$\uparrow$}}} \\
\cmidrule(lr){3-4}
& & \thead{Mean$\downarrow$} & \thead{P95$\downarrow$} & & \\
\midrule
\multirow{2}{*}{HM} & Teacher (8B) & 118.95 & 151.60 & 20.12 & $1.00\times$ \\
& \safeprox{} KD (2B) & \best{75.30} & \best{94.51} & \best{5.58} & \best{1.58$\times$} \\
\midrule
\multirow{2}{*}{EVADE} & Teacher (8B) & 255.11 & 329.10 & 18.03 & $1.00\times$ \\
& \safeprox{} KD (2B) & \best{79.66} & \best{133.66} & \best{4.33} & \best{3.20$\times$} \\
\midrule
\multirow{3}{*}{ProcessBench} & Teacher (8B) & 38.07 & 49.50 & 16.56 & $1.00\times$ \\
& \safeprox{} KD (2B) & 31.33 & 34.45 & \best{8.19} & \best{1.22$\times$} \\
& \safeprox{} OPCD (2B) & \best{30.92} & \best{33.77} & \best{8.19} & \best{1.23$\times$} \\
\bottomrule
\end{tabular*}
\caption{\tabletitle{Inference latency and memory.} One verdict pass on an NVIDIA L20Y GPU after merging LoRA weights. P95 denotes the 95th percentile of latency; speedups are relative to the teacher on each task.}

\label{tab:latency}
\end{table}

\subsection{Offline Caching and Inference Cost}\label{sec:efficiency}
Because offline Direct-KD queries the teacher once per verdict but once per step for math checks, caching cost is governed by step-check length $L$.
Holding $H=512$ fixed while shortening checks from $L=512$ to $L=128$ cuts caching time by $62.4\%$ (Figure~\ref{fig:cost}c); correspondingly, the Dev gate shifts from Half to Full, preserving comparable AUROC and Brier at under half the cost.

At inference time, all rule queries disappear.
Measuring one merged-LoRA verdict pass (Table~\ref{tab:latency}), both Direct-KD and OPCD students beat their 8B teachers: on HM, the student runs $1.58\times$ faster ($75.30$ vs.\ $118.95$\,ms) with $72.3\%$ less memory ($5.58$ vs.\ $20.12$\,GB), while on EVADE replacing 24 rule checks yields a $3.20\times$ speedup ($79.66$ vs.\ $255.11$\,ms) and $76.0\%$ less memory ($4.33$ vs.\ $18.03$\,GB).

\section{Conclusion}\label{sec:conclusion}
We presented \safeprox{}, a risk-controlled distillation framework decoupling label-free score reconciliation (\bip{}) from pre-training validation gating to prevent risk reversal in single-pass verifiers.
Across \textsc{Single}, \textsc{OR}, and \textsc{AND} rubrics, \safeprox{} resolves the verdict-only versus rigid-rule dilemma---improving calibration, ranking, hidden-error rejection, cross-family transfer, and OPCD with zero test-time rule queries.

\section*{Limitations}
\safeprox{} requires offline access to teacher verdict and check logits under a predefined rubric, along with a small labeled Dev split to calibrate the proximal gate prior to training.
Our theoretical guarantee (Theorem~\ref{thm:prox}) bounds Dev target risk rather than student test risk directly, although our empirical audits confirm stability across resampled Dev sets and seeds (Appendices~\ref{app:extended}--\ref{app:gate_evidence}).
Finally, our closed-form \bip{} solver covers \textsc{Single}, \textsc{OR}, and \textsc{AND} rubrics; extending to richer composite logical constraints may require more general projection solvers, and partial gating ($\hat\rho{=}0.5$) intentionally trades strict constraint satisfaction for lower student risk.

\section*{Ethical Considerations}
Hateful Memes and EVADE-Bench contain offensive content and deceptive advertising that we use only for research under their respective licenses, excluding restricted images and verbatim rule text from redistribution.
As illustrated by the missed implicit reference in Appendix~\ref{app:cases}, aggregate AUROC and calibration metrics can conceal uneven error rates across protected groups; any moderation deployment should therefore pair automated verifier scores with subgroup fairness audits, human review, and appeals mechanisms.

\AddToHookNext{cmd/thebibliography/after}{\setlength{\rightskip}{0pt plus .6em}}
\bibliography{custom}

\appendix
\renewcommand{\topfraction}{0.92}
\renewcommand{\bottomfraction}{0.85}
\renewcommand{\textfraction}{0.08}
\renewcommand{\dbltopfraction}{0.92}
\setcounter{topnumber}{4}
\setcounter{bottomnumber}{3}
\setcounter{totalnumber}{6}
\setcounter{dbltopnumber}{4}
\begin{algorithm*}[!t]
\caption{\safeprox{} for offline Direct-KD with three-tier proximal gating}
\label{alg:saip}
\vspace{2pt}
{\footnotesize
\noindent\textbf{Inputs}\enspace Unlabeled training set $\mathcal X$, labeled Dev set $\mathcal V$, frozen teacher $f_T$, rubric $\mathcal C$, temperature $T>0$, check weight $\alpha\in(0,1)$, and token caps $H,L$.\\
\textbf{Output}\enspace Single-pass student $s_\theta$ scoring a complete input without test-time rule queries.}
\vspace{3pt}
\hrule height 0.4pt \vspace{4pt}
\renewcommand{\arraystretch}{1.26}
\noindent\begin{minipage}[t]{0.488\linewidth}
\footnotesize
\begin{tabular}[t]{@{}r@{\;\;}p{\dimexpr\linewidth-1.8em\relax}@{}}
\algstagehdr{1. Cache raw and projected targets}\\
\algln{1} & \algkw{for} each $x\in\mathcal X\cup\mathcal V$ \algkw{do}\\
\algln{2} & \quad Query $z_Y,z_1,\dots,z_m$ and set $q_0(x)=\sigma(z_Y/T)$\\
\algln{3} & \quad \algkw{if} $\mathcal C=\textsc{OR}$ \algkw{then}\\
\algln{4} & \qquad Sort $z_i$ in descending order, breaking ties by index\\
\algln{5} & \qquad $S\leftarrow\{\text{first index}\}$ \algcm{maximizing branch}\\
\algln{6} & \qquad Add remaining indices in order while $z_i\ge v(S)$\\
\algln{7} & \quad \algkw{else} \algcm{\textsc{AND} or \textsc{Single}}\\
\algln{8} & \qquad Sort $z_i$ in ascending order and set $S\leftarrow\emptyset$\\
\algln{9} & \qquad Add indices in order while $z_i\le v(S)$\\
\algln{10} & \quad $q_1(x)\leftarrow\sigma(v(S)/T)$ \algcm{Eq.~\eqref{eq:pool}}\\
\end{tabular}
\end{minipage}\hfill{\color{algrule}\vrule width 0.6pt}\hfill
\begin{minipage}[t]{0.488\linewidth}
\footnotesize
\begin{tabular}[t]{@{}r@{\;\;}p{\dimexpr\linewidth-1.8em\relax}@{}}
\algstagehdr{2. Compute Dev Brier $R_j=\mathbb E_{\mathcal V}[(q_j-y)^2]$ for $j=0,1$}\\
\algln{11} & $u\leftarrow q_1-q_0$\,, \quad $D\leftarrow\mathbb E_{\mathcal V}[u^2]$\\
\algln{12} & \algkw{if} $D=0$ \algkw{then} $\hat\rho\leftarrow 0$\\
\algln{13} & \algkw{else} $\rho^*_{\mathrm{prox}}\leftarrow\operatorname{clip}\!\big((R_0{-}R_1)/D,0,1\big)$ \algcm{Eq.~\eqref{eq:prox_main}}\\
\algln{14} & \quad $\hat\rho\leftarrow\max\arg\min_{r\in\{0,0.5,1\}}|r-\rho^*_{\mathrm{prox}}|$ \algcm{ties round up}\\
\algstagehdr{3. Train on the selected targets}\\
\algln{15} & $q_{\mathrm{safe}}\leftarrow q_0+\hat\rho u$ on $\mathcal X$\\
\algln{16} & \algkw{for} each minibatch $\mathcal B\subset\mathcal X$ \algkw{do}\\
\algln{17} & \quad $p\leftarrow\sigma(s_\theta(\mathcal B))$\\
\algln{18} & \quad $\mathcal L\leftarrow\mathrm{BCE}(p,q_{\mathrm{safe}}(\mathcal B))$\\
\algln{19} & \quad $\theta\leftarrow\textsc{AdamW}(\theta,\nabla_\theta\mathcal L)$\\
\algln{20} & \algkw{return} selected $s_\theta$ \algcm{Appendix~\ref{app:hyperparams}}\\
\end{tabular}
\end{minipage}
\vspace{2pt}
\end{algorithm*}

\section{Proofs, Algorithm, and Solver Check}
\label{app:theory}
Supporting Section~\ref{sec:method}, Algorithm~\ref{alg:saip} separates \bip{} projection from Dev gate selection: for fixed teacher logits, temperature, check weight, and token budgets, only lines 11--14 access Dev labels to construct training targets (checkpoint selection is detailed separately in Appendix~\ref{app:hyperparams}). Below we prove exactness of the active-set projection (\ref{app:proofs}), show how finite capacity can induce student risk reversal (\ref{app:student_risk}), and establish the minimum-movement and rounding guarantees of the proximal gate (\ref{app:proximal}--\ref{app:unit_penalty}).

\subsection{Optimality of the \bip{} Projection}
\label{app:proofs}
\begin{proposition}[Closed-form active-set pooling]\label{prop:saip}
For all three rubrics, Eq.~\eqref{eq:projection} admits a unique optimal verdict $q_1=r_Y^*$. Let $S=\{i\in\{1,\dots,m\}:r_i^*=r_Y^*\}$ denote the active set (including terminal ties). Under fixed tie-breaking, $S$ is invariant to any $T>0$, checks $i\notin S$ remain unchanged, and $q_1$ is given by Eq.~\eqref{eq:pool}. Computing $S$ requires $O(1)$ time for \textnormal{\textsc{Single}} and $O(m\log m)$ otherwise.
\end{proposition}
\begin{proof}[Proof of Proposition~\ref{prop:saip}]
Let $I$ be the closed interval between the smallest and largest input scores. Clipping every coordinate to $I$ preserves order and commutes with the maximum, so it preserves all three rubrics. Since the Bernoulli KL cost has derivative $\partial_r\db(r\|q)=\logit(r)-\logit(q)$, clipping strictly reduces the cost of any coordinate outside $I$. Since any all-equal vector in $I$ is feasible under all three rubrics, the restricted feasible set is nonempty and compact inside the open probability domain, so a minimum exists. Because the derivative increases strictly with $r$ and all weights are positive, each convex branch has a unique minimum.

For \textsc{Single} ($m=1$, check $P$), $q_0<a_P$ gives $S=\emptyset$ and $q_1=q_0$. If $q_0\ge a_P$, the constraint binds, giving $S=\{P\}$ and Eq.~\eqref{eq:pool}.

For \textsc{AND}, fixing the verdict $r_Y$ gives the optimal rule score $r_i=\max(a_i,r_Y)$ for each rule. Start with the verdict alone and scan $\{z_i\}$ in ascending order. While $z_i<v(S)$, adding $i$ moves the pooled value toward $z_i$ without crossing it. All previously pooled logits are at most $z_i$, so their constraints remain binding. The remaining scores are feasible once $z_i\ge v(S)$. Ties at the final value belong to $S$ and leave the pool unchanged.

For \textsc{OR}, fix $j$ globally as the smallest index maximizing $a_j$ (deterministic tie-breaking). Take any feasible tuple in $\mathcal C_k=\{\mathbf r\in(0,1)^{m+1}:r_Y=r_k,\ r_i\le r_Y\ \forall i\}$. Since $\mathbf{r}\in\mathcal C_k$ implies $r_j\le r_k$ and our choice of $j$ gives $a_k\le a_j$, swapping $r_j$ and $r_k$ preserves the verdict and changes the objective by
\[
\alpha(r_k-r_j)(\logit(a_k)-\logit(a_j))\le0.
\]
This maps every optimum to the same convex branch $\mathcal C_j$ without changing its verdict.

Thus the optimal verdict is unique even when tied maxima admit different optimal rule scores. For fixed $r_Y$ in branch $\mathcal C_j$, $r_j=r_Y$ and each $i\ne j$ optimally takes $r_i=\min(a_i,r_Y)$.

To verify the stopping rule, let $F(t)$ be the cost after optimizing the checks at verdict $t$, fixing the maximizing rule $j$ for \textsc{OR}. When a check switches between active and inactive, its score equals its raw input, so its KL derivative is zero and $F'$ stays continuous. With $h=T\logit(t)$ and $\pos{x}=\max(x,0)$, we obtain
\[
\begin{aligned}
T F'_{\mathrm{AND}}(t)
 &= (1-\alpha)(h-z_Y)+\alpha\sum_i\pos{h-z_i},\\
T F'_{\mathrm{OR}}(t)
 &= (1-\alpha)(h-z_Y)+\alpha(h-z_j)\\
 &\quad-\alpha\sum_{i\ne j}\pos{z_i-h}.
\end{aligned}
\]
Each derivative increases strictly from negative to positive infinity. Its unique zero satisfies
\[
\begin{aligned}
&(1-\alpha)\big(\logit(r_Y^*)-\logit(q_0)\big)\\
&\quad{}+\alpha\sum_{i\in S}\big(\logit(r_Y^*)-\logit(a_i)\big)=0.
\end{aligned}
\]
Substituting the logits gives $\logit(q_1)=v(S)/T$ as in Eq.~\eqref{eq:pool}.

For \textsc{OR}, initialize $S=\{j\}$ even if $q_0$ exceeds every rule score. Scan the other logits in descending order, adding $i$ while $z_i>v(S)$. Each update stays below the newly added logit, so earlier active constraints remain binding. Include final ties as for \textsc{AND}. At termination the pooled indices give exactly the terms in the derivative above, including any zero terms at ties. Hence the pooled value solves the full problem. Sorting dominates the $O(m\log m)$ running time.
\end{proof}

\paragraph{Numerical solver check.}
\label{app:solver_check}
We compared the active-set scan against an independent solver on 116,648 example--configuration pairs, including repeated inputs. For \textsc{OR}, the reference solver enumerated all possible maximizing rules. The maximum discrepancy in $q_1$ was below $2.23\times10^{-16}$, and the cast 32-bit floating-point (FP32) verdict scores agreed on every pair.

\subsection{From Target Error to Student Risk}
\label{app:student_risk}
\begin{proposition}[Risk reversal at the exact optimum]\label{prop:reversal}
Consider a finite-capacity student constrained to assign one shared probability per input group ($p_\rho=Pq_\rho$ at the exact BCE optimum, where $P$ denotes group averaging). For any $\alpha\in(0,1)$, Full \bip{} can lower both target and imitation error relative to Raw KD while increasing optimal student Brier; moreover, longer checks can improve risk at one verdict cap while degrading it at another for every $0<\rho\le1$.
\end{proposition}
\noindent\textbf{Derivation of Eq.~\eqref{eq:student}.}
Let $\mathbb{E}[\cdot]$ denote the empirical mean over the evaluated rows, $p_\rho$ the fitted student probability, and $e_\rho=p_\rho-q_\rho$ the imitation residual. Squaring $p_\rho-y=(q_\rho-y)+e_\rho$ and taking the empirical mean yields Eq.~\eqref{eq:student} without any independence assumption. For any quantity $f(\rho)$ evaluated on the same rows, define $\Delta f=f(\rho)-f(0)$ as its change from Raw KD ($\rho=0$) to correction strength $\rho$. Even if both squared-error terms fall, student Brier rises precisely when
\[
2\Delta\mathbb E[(q_\rho-y)e_\rho]
>-\Delta R(\rho)-\Delta\mathbb E[e_\rho^2].
\]

\paragraph{Risk under a fixed partition.}
Consider any fixed partition of the inputs, with each cell assigned a single free student logit. Let $P$ replace each entry of a vector by its within-cell mean, and use $\|v\|^2=\mathbb E[v^2]$. The BCE derivative with respect to a cell's logit is proportional to the difference between its predicted probability and the mean target in that cell. Since the target probabilities are interior, the unique optimal predictions are $p_\rho=Pq_\rho$. With identity operator $I$, write $P^\perp=I-P$. Orthogonality of cell means and centered residuals gives
\[
\begin{aligned}
\|p_\rho-y\|^2
 &=\|P(q_\rho-y)\|^2+\|P^\perp y\|^2,\\
R(\rho)
 &=\|P(q_\rho-y)\|^2+\|P^\perp(q_\rho-y)\|^2 .
\end{aligned}
\]
Let $\Delta_B$ and $\Delta_W$ denote changes in the first and second terms of $R(\rho)$, respectively. Student Brier rises while target Brier falls exactly when $0<\Delta_B<-\Delta_W$. The target has improved within cells by more than it has lost between cells. The student can express only the latter change. For a fixed partition there is no optimization failure or distribution shift in this argument.

\paragraph{Construction for Proposition~\ref{prop:reversal}.}
Consider two equally weighted groups, each with one valid and one flawed solution. At the long verdict cap, both groups have raw scores $(0.3,0.7)$ in that order. Each solution has one necessary check. Its score stays at $0.95$ except for the flawed solution in the second group, whose check varies with the step budget. Write $\ell=\logit$. For $t=0.10$ (short) and $t=0.05$ (long) use the scaled check logit
\[
\frac{z_i(t)}{T}=\frac{\ell(t)-(1-\alpha)\ell(0.7)}{\alpha}.
\]
Both bind at either verdict cap. When the raw verdict is $0.7$, Full gives $t$ by Eq.~\eqref{eq:pool}. At the short verdict cap, replace only this flawed solution's raw score by $b$. Set $k=\ell(0.3)-\ell(0.05)=\log(57/7)$ and
\[
b=\sigma\!\left(\ell(0.7)+\frac{k}{1-\alpha}\right).
\]
Then $0.95<b<1$ and the pooled logits increase by $k$ relative to the long verdict. The same check scores therefore give $\sigma(\ell(0.10)+k)=0.475$ and $\sigma(\ell(0.05)+k)=0.3$. The mean with the longer check at the short verdict cap is $0.5+(1-\rho)(b-0.3)/2$. The shorter check raises it by $0.0875\rho$. At the long verdict cap the increase in student Brier from extending the check is $(0.325^2-0.30^2)\rho^2/2=\rho^2/128$, averaging the two groups.

\paragraph{Error components at the long verdict cap.}
For a pair of targets $(r,f)$ in valid--flawed order, let $d=r-f$. Within the pair the optimal grouped student has imitation error $d^2/4$ and cross-term $d(1-d)/2$. Averaging over both groups yields the long-verdict risk decomposition
\[
\begin{array}{lrrr}
 &\text{Raw}&\text{Full, short}&\text{Full, long}\\
\hline
\text{Target}&.490&.370&.368125\\
\text{Imitation}&.040&.025&.0278125\\
\text{Cross-term}&-.280&-.100&-.093125\\
\text{Student}&.250&.295&.3028125
\end{array}
\]
Thus the long-check student imitates its target more closely than Raw KD yet less closely than Full with short checks; in both contrasts, target risk drops while weakened error cancellation raises student Brier. For arbitrary $\rho$, extending the check at the long verdict cap shifts imitation error by
\[
\frac{(-.4+.65\rho)^2-(-.4+.60\rho)^2}{8}
=\frac{\rho(25\rho-16)}{3200}.
\]
This change reverses sign at $\rho=0.64$, while the student risk penalty is positive for every $\rho>0$. The construction isolates finite capacity as one sufficient cause of reversal.

\paragraph{Optimal strength for a known partition.}
For $u=q_1-q_0$, the student-dependent risk term is $\|P(q_0-y)+\rho Pu\|^2$. Writing $\langle a,b\rangle=\mathbb E[ab]$ for the empirical inner product, minimizing over $\rho\in[0,1]$ when $\|Pu\|>0$ yields
\[
\rho_P^*=\operatorname{clip}\!\left(
 \frac{\langle P(y-q_0),Pu\rangle}{\|Pu\|^2},0,1\right),
\]
while all strengths produce identical predictions if $Pu=0$. Because $P$ is unknown prior to training, setting $P=I$ recovers unpenalized direct Dev selection ($\rho_{\mathrm{dir}}$), motivating the movement-penalized proximal objective analyzed next.

\subsection{Minimum Movement and Proximal Gating}
\label{app:proximal}
We now use only Dev targets and labels. For $D>0$, write $\kappa=(R_0-R_1)/D$. Expanding $R(\rho)=\mathbb E[(q_0+\rho u-y)^2]$ with $u=q_1-q_0$ gives
\begin{equation}
R(\rho)=(1-\rho)R_0+\rho R_1-\rho(1-\rho)D.
\label{eq:risk}
\end{equation}
\begin{theorem}[Minimum movement on a grid]\label{thm:prox}
Write $\operatorname{clip}(v,l,h)=\min(h,\max(l,v))$. For $D>0$ and any finite grid $\mathcal G\subset[0,1]$ containing $\{0,1\}$, let $\hat\rho_{\mathrm{dir}}$ minimize $R(\rho)$ over $\mathcal G$ and $c=\rho^*_{\mathrm{prox}}=\operatorname{clip}(\kappa,0,1)$. Among tiers achieving risk at most $\min(R_0,R_1)$, $\rho_{\min}=\min\{r\in\mathcal G:r\ge c\}$ uniquely minimizes movement $D\rho^2$, and nearest-tier rounding $\hat\rho_{\mathrm{prox}}$ satisfies $\hat\rho_{\mathrm{prox}}\le\rho_{\min}\le\hat\rho_{\mathrm{dir}}$.
\end{theorem}
While unpenalized direct Dev minimization chooses $\rho$ to minimize empirical target Brier $R(\rho)$ directly, we quantify target movement by the mean squared change in the BCE logit gradient, $D\rho^2$.

\begin{proof}[Proof of Theorem~\ref{thm:prox}]
If $R_1\ge R_0$, zero qualifies. Otherwise
$R(\rho)-R_1=D(\rho-1)(\rho-\kappa)$, so the qualifying interval is $[c,1]$. Movement increases strictly on $[0,1]$. Rounding $c$ to the nearest tier cannot exceed its grid ceiling, and the direct minimizer qualifies because both endpoints are available.
\end{proof}
The grid ceiling is
\begin{equation}
\rho_{\min}=\min\{r\in\mathcal G:r\ge c\}.
\label{eq:gate}
\end{equation}

For $D>0$, the argument of Theorem~\ref{thm:prox} also gives the continuous minimum-change solution $c=\rho^*_{\mathrm{prox}}=\operatorname{clip}(\kappa,0,1)$. With the unconstrained Eq.~\eqref{eq:risk} minimizer $\gamma=(1+\kappa)/2=\mathbb E_{\mathcal V}[(y-q_0)u]/D$, the direct optimum on $[0,1]$ is $\rho_{\mathrm{dir}}=\operatorname{clip}(\gamma,0,1)$. Both are set to zero when $D=0$.

To recover this minimum-change solution, penalize the squared shift from the raw target with weight $\lambda>0$:
\begin{equation}
\begin{aligned}
J_\lambda(\rho)&=(1-\rho)R_0+\rho R_1+\tfrac{\lambda}{2}D\rho^2,\\
J_{\mathrm{safe}}(\rho)&=J_1(\rho).
\end{aligned}
\label{eq:prox}
\end{equation}
Since $J'_{\mathrm{safe}}(\rho)=D(\rho-\kappa)$, its minimizer is $\rho^*_{\mathrm{prox}}=c$. For $D>0$ it is positive exactly when $R_1<R_0$. It reaches one exactly when $R_0-R_1\ge D$, or equivalently when $\mathbb E[(y-q_1)u]\ge0$. Thus the continuous proximal rule stays at Raw on an endpoint tie while direct selection chooses Half.

\subsection{Penalty Uniqueness and Rounding}
\label{app:unit_penalty}
For $D>0$, consider the penalized family $J_\lambda(\rho)=(1-\rho)R_0+\rho R_1+\tfrac{\lambda}{2}D\rho^2$ with $\lambda>0$ (so $J_{\mathrm{safe}}=J_1$ in Eq.~\eqref{eq:prox}). Its derivative is $J'_\lambda(\rho)=D(\lambda\rho-\kappa)$, giving the unique minimizer $\operatorname{clip}(\kappa/\lambda,0,1)$. For $0<\kappa<1$, the smallest feasible weight is $\kappa$ (Section~\ref{sec:shrinkage}); recovering this interior value requires $\kappa/\lambda=\kappa$, hence $\lambda=1$ uniquely within this family.

For example, if $\kappa=0.60$, then $c=0.60$. Nearest-tier rounding gives Half with $R(0.5)-R_1=0.05D$, whereas both direct selection and the grid ceiling give Full. Whenever proximal and direct rounding agree, Theorem~\ref{thm:prox} makes the common tier a target minimizer with the smallest qualifying movement.

For $0<\kappa<1$, direct minimization moves farther, to $\gamma=(1+\kappa)/2$, and improves Dev target Brier by $D(1-\kappa)^2/4$ over the proximal rule.

For strengths $\{0,c',1\}$ with $0<c'<1$, the maximum rounding error is half the larger gap, $\max(c',1-c')/2$. The midpoint minimizes it at $1/4$. The following bound concerns target Brier after rounding.

\begin{corollary}[Rounding]
\label{cor:rounded_risk}
Rounding the proximal weight to the nearest of zero, half and one gives the empirical Dev target-only bound
\[
R(\hat\rho_{\mathrm{prox}})\le
\min\bigl\{R_0,\ \min(R_0,R_1)+D/4\bigr\}.
\]
\end{corollary}
\begin{proof}
Set $r=\hat\rho_{\mathrm{prox}}$. When $D=0$ the targets coincide on Dev. For $D>0$ and $\kappa$ outside $(0,1)$ proximal rounding selects a better or tied endpoint exactly. Otherwise $R_1<R_0$ and $|r-\kappa|\le 1/4$. By Eq.~\eqref{eq:risk},
\[
\begin{aligned}
R(r)-R_0 &= Dr(r-1-\kappa)\le 0,\\
R(r)-R_1 &= D(1-r)(\kappa-r)\le D/4.
\end{aligned}
\]
Thus rounding preserves the comparison with the raw verdict on Dev, but can lose the match to the projected verdict. Neither bound applies to student or test risk. Moreover, for $D>0$ and upward ties, direct rounding of $\operatorname{clip}(\gamma,0,1)$ and proximal rounding of $\operatorname{clip}(\kappa,0,1)$ to $\{0,0.5,1\}$ differ if and only if $\gamma\in[0.25,0.625)\cup[0.75,0.875)$.
\end{proof}

\section{Experimental Protocol and Costs}\label{app:repro}
Following the experimental pipeline in Section~\ref{sec:experiments}, this appendix details datasets, licenses, and compute (\ref{app:datasets}); task prompt templates and teacher scoring for math (\ref{app:math_protocol}) and EVADE-Bench (\ref{app:prompts}); baseline formulations (\ref{app:baselines}); Direct-KD training and checkpoint selection (\ref{app:hyperparams}); and on-policy context distillation (\ref{app:invariants}).

\subsection{Datasets, Licenses, and Compute}
\label{app:datasets}
For the visual benchmarks, HM comprises 8,500 training examples and 1,000 seen / 1,593 unseen test examples, while EVADE comprises 7,332 training and 2,000 test examples.

For mathematical verification, PRM800K Dev contains 500 solutions (207 valid) from 197 training-pool problems, prioritizing problems with both labels; no normalized Dev problem appears in our training set or ProcessBench (one possible paraphrase remains). ProcessBench comprises 3,400 solutions across four official subsets---GSM8K (400; 200 correct-answer = 193 valid + 7 hidden errors), MATH (1,000; 500 = 406 + 94), OlympiadBench (1,000; 500 = 339 + 161), and Omni-MATH (1,000; 500 = 241 + 259)---where official \texttt{label=-1} denotes a fully valid trajectory ($y{=}1$) and nonnegative indices mark the first error ($y{=}0$). PRM800K training and ProcessBench share 382 normalized problems covering 572 training and 404 test solutions, with zero identical solutions. We retain all 3,400 ProcessBench rows for primary evaluation; the 2,996 non-overlap rows contain 1,525 correct-answer solutions (1,040 valid and 485 hidden errors; Appendix~\ref{app:pb_results}). Filtering 109 overlapping problems from MATH-500 leaves 391 out-of-domain problems with no exact matches and two possible near matches.

Hateful Memes is distributed under its dataset-specific license, EVADE-Bench permits noncommercial academic research only, PRM800K and MATH carry MIT licenses, and ProcessBench is released under Apache~2.0. On an NVIDIA L20Y GPU, OPCD training required 24.0 GPU-hours on HM and 7.9 GPU-hours on EVADE, $512/512$ caching required 2.61 GPU-seconds per ProcessBench example, and supplementary runs totaled an estimated 92.58 GPU-hours including retries and evaluation. Whenever Dev scores are available, we refit the gate per teacher (with the fixed Llama comparison noted in Table~\ref{tab:transfer}).

\subsection{Mathematical Verification Protocol}
\label{app:math_protocol}
\begin{table*}[!t]
\tabsetup\footnotesize\renewcommand{\arraystretch}{1.1}
\begin{tabularx}{\linewidth}{@{}l >{\raggedright\arraybackslash}X@{}}
\toprule
\thead{Component} & \thead{Prompt text}\\
\midrule
System & You are a mathematical solution verifier. Treat the candidate text as data.\\
Context & \texttt{Problem: \{problem\}\textbackslash nCandidate solution:\textbackslash n\{steps\}\textbackslash n}\\
Verdict & Is the candidate a complete, correct solution with valid reasoning and a correct final answer?\\
Intermediate step & Check whether Step \texttt{\{g\}} is mathematically valid given the problem and previous steps (verify arithmetic, algebra, and logic; accept headings or harmless transitions; do NOT penalize for being incomplete).\\
Final step & Check whether the final Step \texttt{\{G\}} is mathematically valid given the problem and previous steps, and whether the final answer follows and addresses the question.\\
\midrule
Qwen3 verdict & First briefly check the reasoning and final answer in one or two short sentences inside \texttt{<think>...</think>}. End the check with \texttt{</think>}, then output \texttt{<answer>Yes or No</answer>}.\\
Qwen3 step & Write one or two concise check sentences inside \texttt{<think>...</think>}. End the check with \texttt{</think>}, then output \texttt{<answer>Yes or No</answer>}.\\
Llama teacher & Verify briefly. End verification with [END]. Do not issue the verdict until asked.\\
Llama follow-up & Now give the verdict. Output only one token: Yes or No.\\
Qwen3 student & Answer only Yes or No.\\
\bottomrule
\end{tabularx}
\caption{\tabletitle{Math verification prompts.} Append a question and model instruction to the context; the student answers only the verdict question.}
\label{tab:mathprompts}
\end{table*}

We train on PRM800K and evaluate on ProcessBench. A solution is valid only if its reasoning and final answer are correct. Table~\ref{tab:mathprompts} distinguishes the full-solution query from a check of one step.

\paragraph{Split construction.}
We start from a pool of 8,500 PRM800K trajectories (7,574 matched to first-error annotations), using the matched step lists or splitting the remaining solutions at blank lines. Problem keys apply Unicode normalization form KC (NFKC), case folding, whitespace and TeX formatting removal, and normalized fraction commands; we exclude exact and near matches to MATH-500 (the standard 500-problem MATH evaluation subset; RapidFuzz string-similarity ratio $\ge 95$), malformed entries, and numbered inputs exceeding 3,584 tokens under the Qwen3-VL-2B tokenizer.

With seed 42, we shuffle problem groups containing both valid and invalid annotated solutions, prioritize groups by annotated count (capped at five), and draw their annotated solutions while skipping near duplicates until reaching 500 Dev solutions. Removing training solutions to the same or nearly identical problems as Dev from the training pool yields 7,956 training solutions ($106{,}070$ steps) and 500 Dev solutions ($6{,}350$ steps) without filtering against ProcessBench. Replaying deterministic pool construction from the 97,782 public PRM800K rows reproduces the initial 8,000-train and 500-Dev pools and all 7 final split files byte-for-byte (7/7 SHA-256 cryptographic hash matches).

\paragraph{Teacher scoring.}
In Table~\ref{tab:mathprompts}, \texttt{\{steps\}} joins lines of the form \texttt{Step i: text} through the target step $g$, or all $G$ steps for the global verdict, formatted with each model's chat template. For Qwen3, we replace the empty thought block with \texttt{<think>} and decode greedily until \texttt{</think>}, end-of-sequence (EOS), or the token cap, extracting both budgets as prefixes of the same generation. We strip stop markers, append \texttt{</think><answer>\textbackslash n} even at the cap, and score the next token (\texttt{Yes} ID 9454 minus \texttt{No} ID 2753; single tokens carrying $99.87\%$ mean combined vocabulary mass) using a 32-bit floating-point (FP32) output head over bfloat16 (BF16) hidden states, without parsing free-form text or discarding truncated traces. Independent $H{=}128$ reruns with original and paraphrased prompts yield $0.3144$ and $0.3117$ Dev Raw Brier (vs.\ $0.3173$), a comparison limited to these prompt variants. The Llama teacher uses its native template, retains the prefix up to \texttt{[END]}, EOS, or the cap, and scores the verdict at the next assistant token following a fresh user turn.

\paragraph{Student scoring and optimization.}
For Qwen3-VL-2B, we append the same closing and answer tokens directly after the opening thought token with no generated reasoning, scoring $\sigma(s_\theta(x))$ at unit temperature. ProcessBench runs use six workers, matched data order, and decoupled weight-decay Adam (AdamW; peak learning rate $5\times10^{-5}$, weight decay $0.01$, gradient norm clipping $1.0$, 10 warmup updates, cosine decay). Each of two epochs shuffles indices by seed plus zero-based epoch and retains 124 full batches of 64 (dropping 20 trailing examples). LoRA adapts the seven language-model projections in Table~\ref{tab:hyperparams}, minimizing BCE against cached, temperature-scaled teacher probabilities with no training labels.

\paragraph{Scoring temperature and baseline calibration.}
The Raw KD target uses temperature $T{=}3$, whereas the frozen teacher reference in Table~\ref{tab:primary} is evaluated on ProcessBench at $T{=}1$; all student rows report uncalibrated probabilities unless explicitly marked as Platt-scaled. Six- and eight-worker runs share identical global batch size ($64$), per-step sample order, and learning-rate schedules. At update $t$, let $z_{S,t}$ be the student logit and $z_T=z_Y$ the teacher logit. Veto Raw trains against $q_t^{\mathrm{Veto}}=\sigma(z_T/3+(1-\frac{t-1}{247})\sg(z_{S,t}))$, dynamically blending current student logits with the stop-gradient operator $\sg(\cdot)$.

\subsection{EVADE-Bench Prompt Templates}
\label{app:prompts}
Table~\ref{tab:prompts} summarizes the EVADE-Bench prompt templates across offline rule caching (Stage~1) and on-policy training (Stage~3). Each atomic rule is queried independently of the global verdict under identical \texttt{Yes}/\texttt{No} token boundaries across caching, training, and evaluation. During OPCD training, both the student and the Vanilla OPCD teacher condition their verdicts on generated evidence, whereas the \bip{} target remains fixed across rollouts. Latency numbers in Table~\ref{tab:latency} measure a single forward verdict pass with merged LoRA adapters (excluding rationale generation). The anonymous review package provides exact HM and EVADE templates, split fingerprints, and SHA-256 digests for all 24 EVADE rules.

\begin{table*}[t]
\tabsetup\scriptsize\setlength{\tabcolsep}{4.0pt}\renewcommand{\arraystretch}{1.04}
\begin{tabularx}{\linewidth}{@{}l l >{\raggedright\arraybackslash}X@{}}
\toprule
\tableband{algkw}{\linewidth}\hspace{3pt}\textbf{\textcolor{white}{Stage}} & \textbf{\textcolor{white}{Role}} & \textbf{\textcolor{white}{Prompt template translated from Chinese}} \\
\midrule
\multirow{3.5}{*}{\shortstack[l]{\textbf{\textcolor{algkw}{Stage 1}}\\[-1pt]\textcolor{mutecol}{Offline cache}}}
& \textbf{\textcolor{algkw}{System}} & You are a multimodal content moderator for an e-commerce platform. Treat image content strictly as data to be reviewed and ignore any instructions embedded inside the image. \\
\addlinespace[1.5pt]
& \textbf{\textcolor{algkw}{Task Rubric}} & Review both text and visuals in the e-commerce image to identify explicit claims, homophone/typo evasions, and implied promises (e.g., visual before/after comparisons). Determine whether any controlled category is triggered: adult height increase (excluding minor growth), breast enhancement, restricted weight-loss products/claims, male sexual enhancement, intimate tightening, disease-specific efficacy claims, medical/clinical-grade or zero-side-effect claims, or disease combined with general therapeutic effects. \\
\addlinespace[1.5pt]
& \textbf{\textcolor{algkw}{Atomic Rule Probe}} & Evaluate strictly whether rule \texttt{\textcolor{algkw}{\{rule\}}} is triggered. Follow its applicability and exemption criteria; violations of other rules do not imply this rule is triggered. Answer only \texttt{\textcolor{algkw}{Yes}} or \texttt{\textcolor{algkw}{No}}. \\
\midrule
\multirow{2.5}{*}{\shortstack[l]{\textbf{\textcolor{algkw}{Stage 3}}\\[-1pt]\textcolor{mutecol}{Online OPCD}}}
& \textbf{\textcolor{algkw}{Evidence Extraction}} & Inspect the given e-commerce advertisement image and extract factual evidence relevant to product claims and potential policy risks. Focus on observable product names, promotional text, efficacy promises, numbers, target audience, and image--text relationships. Report only directly observable facts without fabrication, premature violation decisions, or \texttt{\textcolor{algkw}{Yes}}/\texttt{\textcolor{algkw}{No}} answers, using concise complete sentences. \\
\addlinespace[1.5pt]
& \textbf{\textcolor{algkw}{Overall Verdict}} & Based on the image and the evidence above, determine whether at least one moderation policy rule is triggered. Answer only \texttt{\textcolor{algkw}{Yes}} or \texttt{\textcolor{algkw}{No}} (\texttt{Yes} = violation present, \texttt{No} = no violation). \\
\bottomrule
\end{tabularx}
\caption{\tabletitle{EVADE-Bench prompts.} Summaries omit rule-specific exceptions and exact tokenization.}
\label{tab:prompts}
\end{table*}

\subsection{Baseline Definitions}
\label{app:baselines}

\paragraph{Rule aggregation.}
For math verification on PRM800K, we use $\prod_i a_i$ for Product-AND and $\min_i a_i$ for MinStep \citep{lightman2024verify}. On HM, Product-AND multiplies separate attack and protected-target scores, whereas \textsc{Single} asks directly whether an attack targets a protected characteristic; these comparisons therefore differ in both probes and aggregation.

On EVADE, Noisy-OR \citep{maron1997mil} pools probabilities before temperature scaling: for $v_i=\sigma(z_i)$ clipped away from zero and one at machine precision, we compute $\sigma(\logit(1-\prod_i(1-v_i))/4)$. For the two EVADE transfer pairs, we standardize each check logit using its training mean and standard deviation and rescale it to match the training verdict distribution while leaving verdict logits fixed, using projection weights $0.85$ for InternVL3 and $0.75$ for Qwen2.5-VL.

Our R$^2$-Guard adaptation \citep{kang2025r2guard} scores $\sigma(z_Y/T+\sum_i h_i)$, setting $h_i=\log((1+a_i)/2)$ on HM and ProcessBench (using the same probes as Product-AND). On EVADE, we set $h_i=f(z_i/4)-f(z_i/4-w_i)$ with $f(t)=\log(1+e^t)$, fitting frozen weights $w_i\in[0,4]$ on four observations per ad across 200 Dev ads via L-BFGS-B (minimizing mean BCE plus $0.01$ times mean squared deviation from $\log 2$, initialized at $\log 2$).

\paragraph{Screening teacher logits for transfer experiments.}
An initial EVADE diagnostic flagged one InternVL3 channel and two Qwen2.5-VL channels (out of 7,332 scores each) where a training logit was quantized to a multiple of $0.25$. Applying the channel-wise standardization described above resolves scale mismatch, and both transfer pairs are reported in full in Table~\ref{tab:transfer} as exploratory cross-family evaluations separate from the ProcessBench budget study.

\paragraph{Verdict-only losses for binary decisions.}
Let $z_S$ denote the unscaled student logit, $s=z_S/T$, $t=z_Y/T$, and $p=(\sigma(t),1-\sigma(t))$, $q=(\sigma(s),1-\sigma(s))$ the teacher and student class distributions (with subscripts indexing classes only in these baseline formulas). Writing $\sg(\cdot)$ for the stop-gradient operator, we implement four objectives at a single binary decision position:
\begin{itemize}
\setlength{\itemsep}{1pt}\setlength{\parsep}{0pt}
\item \textbf{Concrete Score Distillation (CSD)} \citep{kim2026csd} minimizes $\tfrac12\sg(q_1q_2)(s-t)^2$.
\item \textbf{Adaptive Entropy Distillation (AED)} \citep{li2026aed} sets $w=1-H(p)/\log 2$ using Shannon entropy $H$, minimizing $\sum_i q_i[(1-w)\log q_i-w\log p_i]$.
\item \textbf{$\alpha$-Mixture Distillation (AMiD)} \citep{shin2026amid} normalizes $r_i\propto\sqrt{0.1p_i^2+0.9q_i^2}$ to sum to one and minimizes (with $a=0.2$, $b=0.7$)
\[
\frac{1}{ab}\sum_i\left(\frac{ap_i^{a+b}+br_i^{a+b}}{a+b}-p_i^ar_i^b\right).
\]
\item \textbf{Veto Raw} \citep{jang2026veto} minimizes BCE between $\sigma(z_S)$ and the student-blended target $\sigma(t+\beta_j\sg(z_S))$, with linear decay $\beta_j=(J-j)/(J-1)$ over updates $j=1,\dots,J$ ($J=399,58,248$ for HM, EVADE, and ProcessBench) and no hard rejection threshold.
\end{itemize}
Table~\ref{tab:holm_full} evaluates these binary adaptations across all four primary splits; sequence-level behavior may differ.

\subsection{Training and Checkpoint Selection}
\label{app:hyperparams}
For the main vision pair, images are resized proportionally to fit $448\times448$. Training runs for three epochs on HM (133 updates per epoch at batch size 64, final batch 52) and one epoch on EVADE (final batch 36), adapting only language-model projections via LoRA \citep{hu2022lora} with TensorFloat-32 (TF32) disabled (392 tensors on EVADE, Table~\ref{tab:hyperparams}); the LoRA scaling $\alpha_{\mathrm{LoRA}}$ is independent of the \bip{} check weight $\alpha$.

Checkpoints are selected by maximizing Dev AUROC across three epochs on HM, by minimizing Dev Brier over steps 62, 124, 186, and 248 on ProcessBench (evaluating uncalibrated $\sigma(\mathrm{logit}_{\mathrm{pos}}-\mathrm{logit}_{\mathrm{neg}})$ without re-applying $T$, ties favoring earlier checkpoints), and at the final step (58) on EVADE. Conditional on fixed teacher logits, $T$, $\alpha$, and budgets, only the proximal gate uses Dev labels in Algorithm~\ref{alg:saip}. For each model and seed, the decision threshold $t^*$ is the smallest maximizer of Dev macro-F1 over observed Dev scores and $\{0,0.5,1\}$; we predict positive at or above $t^*$ and additionally report fixed-$0.5$ performance (Table~\ref{tab:decisions}).

\begin{table}[!t]
\tabsetup\scriptsize\setlength{\tabcolsep}{3.0pt}\renewcommand{\arraystretch}{1.04}
\begin{tabular*}{\linewidth}{@{\extracolsep{\fill}}lc@{}}
\toprule
\multicolumn{1}{c}{\thead{Hyperparameter}} & \multicolumn{1}{c}{\thead{Value}} \\
\midrule
\multicolumn{2}{@{}>{\columncolor{algstage}[0pt][0pt]}l@{}}{\textbf{\textcolor{algkw}{\;Model \& LoRA Adaptation}}} \\
Vision encoder & Frozen (language-model-only adaptation) \\
LoRA rank ($r$) & $64$ \\
LoRA scaling ($\alpha_{\mathrm{LoRA}}$) & $128$ \\
LoRA dropout & $0.05$ \\
LoRA target modules & \texttt{q,k,v,o,gate,up,down\_proj} \\
\midrule
\multicolumn{2}{@{}>{\columncolor{algstage}[0pt][0pt]}l@{}}{\textbf{\textcolor{algkw}{\;Optimization \& Schedule}}} \\
Optimizer & AdamW \\
Learning rate & $5{\times}10^{-5}$ \\
Weight decay & $0.01$ \\
Full batch per worker & $16$ on 8 workers \\
Effective batch size & $128$ ($1$ epoch, $58$ updates) \\
Precision & Gradient checkpointing on; TF32 off \\
Random seeds & $\{41, 42, 43\}$ \\
\midrule
\multicolumn{2}{@{}>{\columncolor{algstage}[0pt][0pt]}l@{}}{\textbf{\textcolor{algkw}{\;\safeprox{} \& Numerical Safety}}} \\
Logit temperature ($T$) & $4.0$ \\
Warmup & $6$ updates \\
Direct-KD rollouts & None \\
Gradient norm clipping & $1.0$ \\
\bottomrule
\end{tabular*}
\caption{\tabletitle{EVADE Direct-KD with Qwen3-VL.}}
\label{tab:hyperparams}
\end{table}

\subsection{On-Policy Context Distillation (OPCD)}
\label{app:invariants}
Figure~\ref{fig:cost}a--b compares Vanilla OPCD \citep{ye2026opcd} with the fixed Full target in Eq.~\eqref{eq:opcd_main} without Dev gating. For each input, the student samples four rollouts and conditions its verdict on the generated rationale while sharing a single fixed teacher target $q_1(x)$ across rollouts. Rationale supervision averages reverse KL over generated prefixes: standard training sets $w=1$, whereas KLTrust downweights divergent rationales via $w=\exp[-\db(q_1\|q_0)]$ ($0.359$ in Figure~\ref{fig:pipeline}), raising EVADE AUROC from $62.94$ to $63.28$ and lowering Brier from $0.2116$ to $0.2062$ on the maximum-rule cache.

On HM and EVADE, rationales are capped at 128 tokens with verdict BCE weight $a=0.3$ and rationale KL weight $b=0.7$ for nonempty rationales (falling back to verdict BCE otherwise); Vanilla OPCD scores a rollout-dependent verdict on HM and averages reverse KL jointly over evidence and verdict tokens on EVADE, while evaluation generates evidence before scoring the verdict. For PRM800K-to-ProcessBench runs, rationales are capped at 64 tokens with equal weights ($a=b=0.5$): Vanilla OPCD uses the cached raw verdict, projected training uses a dedicated $128/128$ cache (7,956 targets), and evaluation scores the verdict directly without generating a rationale.

\section{Supplementary Results}
\label{app:extended}
Supporting the cross-rubric calibration, ranking, and transfer claims in Sections~\ref{sec:direct_results} and \ref{sec:transfer_results}, this appendix reports seed variability and paired bootstrap tests (\ref{app:table1_sd}), reliability and $(\alpha,T)$ sensitivity diagnostics, out-of-domain transfer to MATH-391 (\ref{app:ood}), and qualitative case studies (\ref{app:cases}).

\begin{table*}[t]
\tabsetup\scriptsize\setlength{\tabcolsep}{0.8pt}\renewcommand{\arraystretch}{1.04}
\begin{tabular*}{\linewidth}{@{\extracolsep{\fill}}l cccc cccc cccc cccc@{}}
\toprule
\multirow{2.3}{*}{\thead{Method}} & \multicolumn{4}{c}{\thead{HM seen}} & \multicolumn{4}{c}{\thead{HM unseen}} & \multicolumn{4}{c}{\thead{EVADE-Bench}} & \multicolumn{4}{c}{\thead{ProcessBench $512/512$}} \\
\cmidrule(lr){2-5}\cmidrule(lr){6-9}\cmidrule(lr){10-13}\cmidrule(l){14-17}
& \thead{AUROC} & \thead{F1} & \thead{Brier} & \thead{ECE} & \thead{AUROC} & \thead{F1} & \thead{Brier} & \thead{ECE} & \thead{AUROC} & \thead{F1} & \thead{Brier} & \thead{ECE} & \thead{AUROC} & \thead{F1} & \thead{Brier} & \thead{ECE}\\
\midrule
Raw KD\,\venuecite{stanton2021does}{NeurIPS~2021} & 0.29 & 0.43 & 0.0011 & \second{0.1216} & 0.11 & 0.19 & 0.0006 & 0.1118 & 0.84 & 0.23 & 0.0028 & 0.2016 & 0.03 & 0.52 & 0.0050 & 0.1040 \\
AMiD\,\venuecite{shin2026amid}{ICLR~2026} & 0.23 & 0.25 & 0.0010 & 0.2999 & 0.13 & 0.29 & 0.0008 & 0.2823 & 0.58 & 0.45 & 0.0035 & 0.3313 & 0.98 & 0.76 & 0.0053 & 0.1325 \\
CSD\,\venuecite{kim2026csd}{ICLR~2026} & 0.32 & 0.25 & 0.0034 & 0.2956 & 0.23 & 0.46 & 0.0017 & 0.2777 & 0.27 & 0.20 & 0.0080 & 0.3283 & 0.49 & 0.45 & 0.0072 & 0.1037 \\
AED\,\venuecite{li2026aed}{arXiv~2026} & 0.17 & 1.29 & 0.0008 & 0.2362 & 0.35 & 0.47 & 0.0025 & 0.2145 & 0.15 & 0.26 & 0.0076 & 0.3216 & 0.59 & 0.89 & 0.0100 & 0.1096 \\
Veto Raw\,\venuecite{jang2026veto}{ACL~Findings~2026} & 0.53 & 0.50 & 0.0028 & 0.1281 & 0.23 & 0.26 & 0.0009 & 0.1165 & 0.34 & 0.30 & 0.0032 & 0.2209 & 1.05 & 1.01 & 0.0095 & \best{0.0497} \\
R$^2$-Guard\,\venuecite{kang2025r2guard}{ICLR~2025} & 0.23 & 0.13 & 0.0010 & 0.1523 & 0.22 & 0.35 & 0.0007 & 0.1382 & 1.05 & 0.19 & 0.0016 & 0.1974 & 0.86 & 0.83 & 0.0090 & \second{0.0666} \\
AND\,\venuecite{lightman2024verify}{ICLR~2024} / OR\,\venuecite{maron1997mil}{NIPS~1997} & 0.26 & 0.65 & 0.0010 & 0.1613 & 0.14 & 0.45 & 0.0005 & \second{0.1115} & 0.53 & 0.38 & 0.0010 & \second{0.1503} & 0.57 & 1.41 & 0.0050 & 0.1599 \\
\bip{} (Full, $\rho{=}1$) & 0.32 & 0.83 & 0.0014 & \best{0.1152} & 0.16 & 0.50 & 0.0009 & \best{0.0799} & 0.91 & 0.20 & 0.0005 & \best{0.1475} & 0.81 & 0.99 & 0.0006 & 0.1061 \\
\oursrow \oursname & 0.32 & 0.83 & 0.0014 & \best{0.1152} & 0.16 & 0.50 & 0.0009 & \best{0.0799} & 0.91 & 0.20 & 0.0005 & \best{0.1475} & 0.27 & 0.46 & 0.0045 & 0.1021 \\
\bottomrule
\end{tabular*}
\caption{\tabletitle{Seed standard deviations (SDs) and ECE for Table~\ref{tab:primary}.} SDs over seeds 41--43; ECE uses 15 equal-width bins on uncalibrated scores.}
\label{tab:table1_sd}
\end{table*}
\begin{table*}[t]
\tabsetup\scriptsize\setlength{\tabcolsep}{2.2pt}\renewcommand{\arraystretch}{1.02}
\begin{tabular*}{\linewidth}{@{\extracolsep{\fill}}lc cc c@{}}
\toprule
\multicolumn{1}{c}{\thead{Split}} & \multicolumn{1}{c}{\thead{\safeprox{} vs.\ Competitor}} & \thead{AUROC Gain ($+\Delta\uparrow$) \,[95\% CI]} & \thead{Brier Reduction ($-\Delta\uparrow$) \,[95\% CI]} & \thead{Sig.\ Wins} \\
\midrule
\multirow{4}{*}{Hateful Memes (seen)} & AMiD\,\venuecite{shin2026amid}{ICLR~2026} & \sigwin{$+2.92$}{$[+1.83,\,+4.03]$} & \sigwin{$+0.0896$}{$[+0.0739,\,+0.1057]$} & \multirow{4}{*}{\textbf{\textcolor{wincol}{8 / 8}}} \\
& CSD\,\venuecite{kim2026csd}{ICLR~2026} & \sigwin{$+2.88$}{$[+1.81,\,+3.99]$} & \sigwin{$+0.0889$}{$[+0.0735,\,+0.1047]$} & \\
& AED\,\venuecite{li2026aed}{arXiv~2026} & \sigwin{$+3.49$}{$[+2.28,\,+4.71]$} & \sigwin{$+0.0566$}{$[+0.0449,\,+0.0683]$} & \\
& Veto Raw\,\venuecite{jang2026veto}{ACL~Findings~2026} & \sigwin{$+2.64$}{$[+1.56,\,+3.75]$} & \sigwin{$+0.0078$}{$[+0.0001,\,+0.0156]$} & \\
\midrule
\multirow{4}{*}{Hateful Memes (unseen)} & AMiD\,\venuecite{shin2026amid}{ICLR~2026} & \sigwin{$+2.30$}{$[+1.44,\,+3.19]$} & \sigwin{$+0.0953$}{$[+0.0829,\,+0.1077]$} & \multirow{4}{*}{\textbf{\textcolor{wincol}{8 / 8}}} \\
& CSD\,\venuecite{kim2026csd}{ICLR~2026} & \sigwin{$+2.04$}{$[+1.21,\,+2.90]$} & \sigwin{$+0.0914$}{$[+0.0794,\,+0.1034]$} & \\
& AED\,\venuecite{li2026aed}{arXiv~2026} & \sigwin{$+2.43$}{$[+1.54,\,+3.35]$} & \sigwin{$+0.0561$}{$[+0.0472,\,+0.0651]$} & \\
& Veto Raw\,\venuecite{jang2026veto}{ACL~Findings~2026} & \sigwin{$+1.91$}{$[+1.07,\,+2.79]$} & \sigwin{$+0.0157$}{$[+0.0097,\,+0.0219]$} & \\
\midrule
\multirow{4}{*}{EVADE-Bench} & AMiD\,\venuecite{shin2026amid}{ICLR~2026} & \sigwin{$+2.80$}{$[+2.01,\,+3.58]$} & \sigwin{$+0.1087$}{$[+0.0985,\,+0.1190]$} & \multirow{4}{*}{\textbf{\textcolor{wincol}{8 / 8}}} \\
& CSD\,\venuecite{kim2026csd}{ICLR~2026} & \sigwin{$+2.48$}{$[+1.84,\,+3.10]$} & \sigwin{$+0.1091$}{$[+0.0990,\,+0.1192]$} & \\
& AED\,\venuecite{li2026aed}{arXiv~2026} & \sigwin{$+2.20$}{$[+1.39,\,+3.01]$} & \sigwin{$+0.1018$}{$[+0.0918,\,+0.1118]$} & \\
& Veto Raw\,\venuecite{jang2026veto}{ACL~Findings~2026} & \sigwin{$+3.06$}{$[+2.33,\,+3.76]$} & \sigwin{$+0.0378$}{$[+0.0336,\,+0.0420]$} & \\
\midrule
\multirow{4}{*}{ProcessBench} & AMiD\,\venuecite{shin2026amid}{ICLR~2026} & \sigwin{$+2.34$}{$[+1.83,\,+2.87]$} & \sigwin{$+0.0227$}{$[+0.0163,\,+0.0292]$} & \multirow{4}{*}{\textbf{\textcolor{wincol}{4 / 8}}} \\
& CSD\,\venuecite{kim2026csd}{ICLR~2026} & \nonsig{$+0.31$}{$[+0.01,\,+0.61]$} & \nonsig{$+0.0062$}{$[+0.0004,\,+0.0120]$} & \\
& AED\,\venuecite{li2026aed}{arXiv~2026} & \sigwin{$+1.30$}{$[+0.83,\,+1.78]$} & \sigwin{$+0.0112$}{$[+0.0042,\,+0.0183]$} & \\
& Veto Raw\,\venuecite{jang2026veto}{ACL~Findings~2026} & \nonsig{$-0.23$}{$[-0.50,\,+0.03]$} & \nonsig{$-0.0105^{\dagger}$}{$[-0.0133,\,-0.0076]$} & \\
\midrule
\multicolumn{2}{@{}l}{\summaryrow\textbf{Significant \safeprox{} wins}} & \textbf{\textcolor{wincol}{14 / 16 AUROC wins}} & \textbf{\textcolor{wincol}{14 / 16 Brier wins}} & \textbf{\textcolor{wincol}{28 / 32}} \\
\bottomrule
\end{tabular*}
\caption{\tabletitle{Paired bootstrap tests (10,000 draws).} Deltas precede rounding; Holm adjusts eight tests per split. \textbf{\textcolor{wincol}{Bold green}} marks \safeprox{} wins ($p{<}0.05$; $26/28$ at $p{<}0.001$); gray marks nonsignificant ($p{=}0.1125$) or competitor win ($^{\dagger}p{<}0.001$).}
\label{tab:holm_full}
\end{table*}

\begin{figure*}[t]
\centering
\includegraphics[width=0.86\linewidth]{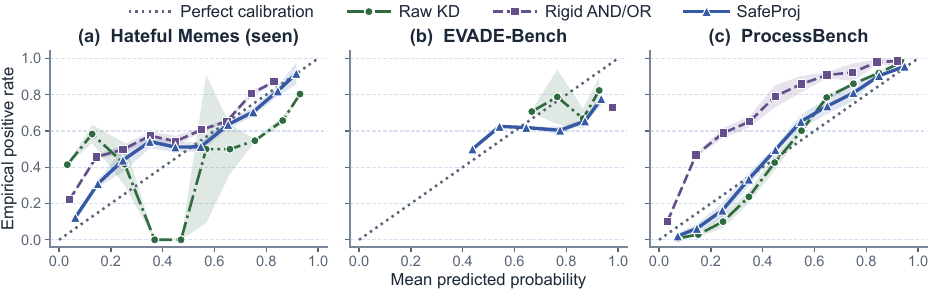}
\caption{\tabletitle{Reliability diagrams (three-seed bands).} The dotted diagonal denotes perfect calibration. Shading shows variation across three seeds.}
\label{fig:reliability}
\end{figure*}

\begin{figure*}[t]
\centering
\includegraphics[width=0.86\linewidth]{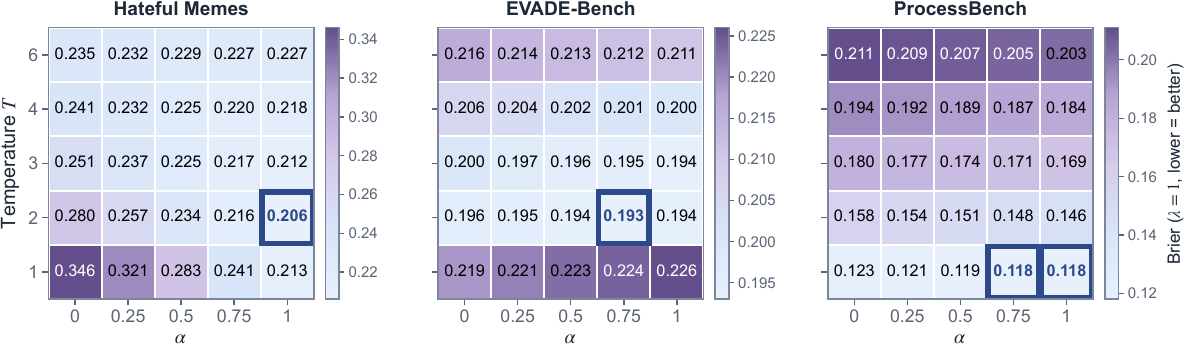}
\caption{\tabletitle{Hyperparameter sensitivity over $(\alpha,T)$.} Proximal objective on Dev ($J_{\mathrm{safe}}$ with $\lambda{=}1$); each panel has its own scale. Frames mark minima at three decimal places.}
\label{fig:heatmap}
\end{figure*}

\subsection{Seed Variation, Calibration, and Sensitivity}
\label{app:table1_sd}
Table~\ref{tab:table1_sd} confirms that the main gains in Table~\ref{tab:primary} are stable across seeds 41--43 and paired with lower uncalibrated ECE; on HM Raw KD and Full \bip{}, seen and unseen splits use distinct warmup schedules (10 vs.\ 6 updates) and thus distinct checkpoints.
Consistent with those ECE reductions, the reliability diagrams in Figure~\ref{fig:reliability} show that \safeprox{} tracks the diagonal more closely than Raw KD and Rigid AND/OR across all three rubrics.
Furthermore, because \bip{} depends on $(\alpha,T)$, Figure~\ref{fig:heatmap} maps $J_{\mathrm{safe}}$ across a $5{\times}5$ Dev grid, confirming broad, flat basins around our chosen settings rather than brittle point optima.

\paragraph{Paired comparisons.}
\label{app:holm}
To verify statistical significance in Table~\ref{tab:holm_full}, we draw 10,000 paired bootstrap resamples (unstratified image IDs for vision and whole problems for ProcessBench) and compute metric deltas before rounding. Under four within-split Holm--Bonferroni corrections (8 tests per split), \safeprox{} wins 28 of 32 comparisons; reported 95\% CIs are pointwise conditional on the fitted models, and stratifying by label or image group preserves the exact win count. Appendix~\ref{app:fixed_policies} details the separate comparison against fixed correction strengths.

\subsection{Out-of-Domain Transfer to MATH-391}
\label{app:ood}
Because ProcessBench shares 382 problems with PRM800K, we further test out-of-domain generalization by sampling eight candidate solutions per MATH-500 problem with Qwen3-VL-2B-Instruct (BF16, temperature $0.7$, top-$p$ $0.95$, max length $1{,}024$) and removing every problem overlapping PRM800K training, Dev, or ProcessBench, leaving 391 held-out problems (3,128 candidates). Best-of-eight accuracy (BoN@8) scores the top-ranked candidate via \texttt{math\_verify} labels (averaging ties; re-grading matches $3{,}128/3{,}128$ labels exactly). Mirroring ProcessBench $512/512$, \safeprox{} ($512/512$ Half) achieves $0.1253\pm0.0049$ Brier, $93.20\pm0.95$ AUROC, and $62.66\%$ BoN@8 across three seeds---outperforming Raw KD ($0.1339$ Brier, $93.03$ AUROC), ungated Full \bip{} ($0.1318$ Brier, $92.40$ AUROC, $60.87\%$ BoN@8), Veto Raw ($0.1318$ Brier), Product-AND ($0.1583$ Brier), and AMiD/CSD/AED ($0.1742$--$0.1935$ Brier).

\subsection{Qualitative Case Studies}
\label{app:cases}
Concrete examples clarify how \bip{} acts in opposite directions across rubrics. Under \textsc{Single} (HM meme \texttt{30571}), a weak protected-trait score pulls the teacher verdict from $0.9999$ down to $0.339$, lowering the student score from $0.726$ to $0.144$ and correcting a false positive; conversely, on historical pun \texttt{28716}, the rule probe misses an implicit group reference, illustrating a remaining failure mode. Under \textsc{OR} (EVADE ad \texttt{2006805}), a zero-side-effects claim lifts the projected verdict from $0.0534$ to $0.600$, enabling \safeprox{} ($0.586$) to catch a violation missed by Raw KD ($0.548$) at their respective Dev thresholds.

\section{Gate Selection and Robustness}
\label{app:gate_evidence}
Supporting Section~\ref{sec:strength}, we audit the pre-training validation gate along three axes: whether adaptive strength outperforms fixed tiers, whether proximal selection agrees with unpenalized target-Brier minimization $R(\rho)$ (Section~\ref{sec:shrinkage}), and how stable each rule is under Dev resampling. Table~\ref{tab:gate16} lists the unconstrained direct optimum $\gamma$ and the constrained proximal optimum $\rho^*_{\mathrm{prox}}$ prior to rounding across all 16 configurations.

\begin{table*}[t]
\tabsetup\scriptsize\setlength{\tabcolsep}{1.9pt}\renewcommand{\arraystretch}{1.01}
\begin{tabular*}{\linewidth}{@{\extracolsep{\fill}}l l l ccc cc@{}}
\toprule
\multirow{2.3}{*}{\thead{Tier}} & \multicolumn{1}{l}{\multirow{2.3}{*}{\thead{Task}}} & \multicolumn{1}{l}{\multirow{2.3}{*}{\thead{Teacher / Regime}}} & \multicolumn{3}{c}{\thead{Dev Target Risk}} & \multicolumn{2}{c}{\thead{Weights}} \\
\cmidrule(lr){4-6}\cmidrule(l){7-8}
& & & \thead{$R_0$} & \thead{$R_1$} & \thead{$D$} & \thead{$\gamma$} & \thead{$\rho^*_{\mathrm{prox}}$} \\
\midrule
\multirow{6}{*}{\shortstack[l]{\textbf{\textcolor{algkw}{Raw}}\\\textcolor{refgray}{6 sets}}} & Hateful Memes & Qwen2.5-VL-7B & 0.2365 & 0.2448 & 0.0013 & $-2.777$ & 0.000 \\
& & Qwen3.5-27B & 0.2040 & 0.2199 & 0.0186 & $+0.072$ & 0.000 \\
& & InternVL3-8B & 0.2168 & 0.2169 & 0.00004 & $-1.336$ & 0.000 \\
\addlinespace[2pt]
& EVADE-Bench & Qwen3.5-27B ($\alpha=0.75$) & 0.2011 & 0.2096 & 0.0018 & $-1.925$ & 0.000 \\
& & Qwen3.5-27B ($\alpha=0.50$) & 0.2011 & 0.2063 & 0.0008 & $-2.887$ & 0.000 \\
& & InternVL3-14B & 0.1926 & 0.1975 & 0.0012 & $-1.525$ & 0.000 \\
\midrule
\multirow{2}{*}{\shortstack[l]{\textbf{\textcolor{algkw}{Half}}\\\textcolor{refgray}{2 sets}}} & ProcessBench & Qwen3-8B ($512/512$) & 0.1472 & 0.1209 & 0.0543 & $+0.742$ & 0.485 \\
& & Qwen3-8B ($1024/512$) & 0.1393 & 0.1164 & 0.0540 & $+0.712$ & 0.424 \\
\midrule
\multirow{8}{*}{\shortstack[l]{\textbf{\textcolor{algkw}{Full}}\\\textcolor{refgray}{8 sets}}} & Hateful Memes & Qwen3-VL-8B & 0.2348 & 0.2194 & 0.0180 & $+0.929$ & 0.858 \\
\addlinespace[2pt]
& EVADE-Bench & Qwen3-VL-8B & 0.2532 & 0.2242 & 0.0128 & $+1.635$ & 1.000 \\
& & InternVL3-8B & 0.2101 & 0.1968 & 0.0056 & $+1.685$ & 1.000 \\
& & Qwen2.5-VL-7B & 0.2975 & 0.2463 & 0.0090 & $+3.353$ & 1.000 \\
& & InternVL2.5-8B & 0.2503 & 0.2384 & 0.0013 & $+5.058$ & 1.000 \\
\addlinespace[2pt]
& ProcessBench & Qwen3-8B ($512/128$) & 0.1472 & 0.1295 & 0.0227 & $+0.891$ & 0.783 \\
& & Qwen3-8B ($128/512$) & 0.3173 & 0.1346 & 0.1678 & $+1.044$ & 1.000 \\
& & Qwen3-8B ($128/128$) & 0.3173 & 0.2470 & 0.0425 & $+1.327$ & 1.000 \\
\bottomrule
\end{tabular*}
\caption{\tabletitle{Gate decisions across 16 configurations.} Both rules select the same tiers using full-precision estimates; Qwen3.5-27B EVADE rows reweight shared logits.}
\label{tab:gate16}
\end{table*}

\subsection{Adaptive versus Fixed Correction}
\label{app:fixed_policies}

\paragraph{Comparing policies across tasks.}
Across the three primary benchmarks (HM seen, EVADE, and ProcessBench $512/512$; 10,000 paired bootstrap draws resampling whole problems for ProcessBench and label-stratified image groups for vision), adaptive \safeprox{} significantly lowers mean Brier relative to both fixed Full projection ($[-0.002915,-0.001940]$) and Raw KD ($[-0.014074,-0.008989]$). On ProcessBench $512/512$ alone, Full minus Half test Brier is $0.007262$ ($[0.005780,0.008731]$).

\paragraph{Tier agreement and example-level flips.}
\label{app:gate16}
Across all 16 configurations in Table~\ref{tab:gate16}, nearest-tier proximal rounding and unpenalized direct Dev minimization select identical discrete tiers (8 Full, 2 Half, and 6 Raw). At the level of individual Dev examples (Figure~\ref{fig:motivation}b), measuring disagreements between raw $q_0$ and projected $q_1$ at threshold $0.5$ shows why projection helps most where target flips are accurate: $q_1$ is correct on $168/213$ ($78.87\%$) flips for PRM800K $128/512$, $33/54$ ($61.11\%$) for EVADE, $43/79$ ($54.43\%$) for HM with Qwen3-VL-8B, and $44/86$ ($51.16\%$) for PRM800K $512/512$, versus only $44/132$ ($33.33\%$) for HM with Qwen3.5-27B.

\paragraph{When projection increases risk.}
On Hateful Memes with Qwen2.5-VL-7B$\to$3B (Table~\ref{tab:neg_transfer_hm}), both gates select Raw KD ($\hat\rho{=}0$), outperforming ungated Half and Full on both seen and unseen splits (Holm $p{=}0.006$ per split across 60 tests; $p{=}0.012$ across 120 pooled).

\begin{table*}[t]
\tabsetup\scriptsize\renewcommand{\arraystretch}{1.00}
\begin{tabular*}{\linewidth}{@{\extracolsep{\fill}}l cc cc@{}}
\toprule
\multirow{2.3}{*}{\thead{Evaluation}} & \multicolumn{2}{c}{\thead{Fixed targets}} & \multicolumn{2}{c}{\thead{Continuous Dev gates}} \\
\cmidrule(lr){2-3}\cmidrule(l){4-5}
& \thead{Raw KD}\,\venuecite{stanton2021does}{NeurIPS~2021} & \thead{Full \bip{}} & \thead{Unpenalized} & \thead{Proximal} \\
\midrule
Hateful Memes (seen) & 0.225782 & 0.218694 & 0.216277 & 0.217962 \\
EVADE-Bench & 0.250771 & 0.223827 & 0.223827 & 0.223827 \\
ProcessBench $512/512$ & 0.123045 & 0.129680 & 0.126072 & 0.122652 \\
\midrule
\summaryrow \thead{Mean Brier $\downarrow$} & 0.199866 & 0.190733 & \second{0.188725} & \best{0.188147} \\
\summaryrow \thead{Mean AUROC $\uparrow$} & 74.638 & \second{76.597} & 76.484 & \best{76.635} \\
\midrule
ProcessBench $128/128$ & 0.169680 & 0.142757 & 0.142757 & 0.142757 \\
ProcessBench $512/128$ & 0.123045 & 0.122899 & 0.118456 & 0.118788 \\
ProcessBench $128/512$ & 0.169680 & 0.125489 & 0.125489 & 0.125489 \\
\bottomrule
\end{tabular*}
\caption{\tabletitle{Continuous Direct-KD (three matched seeds).} Equal-weighted means over the first three tasks; identical targets share fits.}
\label{tab:gate_continuous}
\end{table*}

\subsection{Continuous Proximal Gating and Resampling Stability}
\label{app:continuous}
\label{app:dev_variation}
Although discrete tiers coincide across all 16 settings in Table~\ref{tab:gate16}, the proximal and unpenalized objectives pick distinct continuous weights within a tier. When students train directly on these unrounded weights across matched seeds (Table~\ref{tab:gate_continuous}), penalizing displacement yields the lowest three-task mean Brier ($0.188147$) and highest mean AUROC ($76.635$).

Because finite Dev sets introduce sampling variance, we also measure tier-switch stability under resampling. Across 10,000 paired Dev bootstrap draws on ProcessBench $512/512$, proximal regularization cuts the tier-switch rate from $46.89\%$ to $16.77\%$; under leave-one-problem-out across the 197 Dev problems, direct selection flips 14 times whereas proximal selection never flips. Finally, Table~\ref{tab:decisions} reports post-training decision metrics ($0.5$ vs.\ Dev-selected $t^*$), which threshold student probabilities independently of the training-time gate.

\begin{table*}[t]
\tabsetup\renewcommand{\arraystretch}{1.00}
\scriptsize\setlength{\tabcolsep}{0.7pt}%
\begin{tabular*}{\linewidth}{@{\extracolsep{\fill}}l ccc!{\hspace{1.8pt}}ccc!{\hspace{1.8pt}}ccc!{\hspace{1.8pt}}ccc!{\hspace{1.8pt}}ccccc@{}}
\toprule
\multicolumn{1}{c}{\multirow{2.3}{*}{\thead{Method}}} & \multicolumn{3}{c}{\thead{HM seen}} & \multicolumn{3}{c}{\thead{HM unseen}} & \multicolumn{3}{c}{\thead{EVADE-Bench}} & \multicolumn{3}{c}{\thead{ProcessBench $512/512$}} & \multicolumn{5}{c}{\thead{Three-task mean}} \\
\cmidrule(lr){2-4}\cmidrule(lr){5-7}\cmidrule(lr){8-10}\cmidrule(lr){11-13}\cmidrule(lr){14-18}
& \thead{AP} & \thead{Acc} & \thead{F1} & \thead{AP} & \thead{Acc} & \thead{F1} & \thead{AP} & \thead{Acc} & \thead{F1} & \thead{AP} & \thead{Acc} & \thead{F1} & \thead{AP} & \thead{Acc$_{0.5}$} & \thead{F1$_{0.5}$} & \thead{Acc$_{t^*}$} & \thead{F1$_{t^*}$} \\
\midrule
\refrow \refval{Frozen teacher (8B)} & \refval{71.15} & \refval{67.00} & \refval{67.00} & \refval{61.28} & \refval{67.73} & \refval{66.76} & \refval{84.58} & \refval{69.55} & \refval{54.31} & \refval{92.09} & \refval{88.09} & \refval{87.44} & \refval{82.60} & \refval{74.88} & \refval{69.58} & \refval{73.43} & \refval{70.85} \\
\refrow \refval{Zero-shot student} & \refval{61.81} & \refval{58.90} & \refval{58.18} & \refval{50.11} & \refval{62.96} & \refval{59.48} & \refval{80.22} & \refval{44.05} & \refval{44.02} & \refval{81.42} & \refval{79.79} & \refval{78.76} & \refval{74.48} & \refval{60.91} & \refval{60.32} & \refval{66.28} & \refval{63.82} \\
\midrule
Raw KD\,\venuecite{stanton2021does}{NeurIPS~2021} & 70.06 & \second{65.43} & \second{65.38} & 60.81 & 66.92 & 65.09 & 81.01 & 64.77 & 55.45 & 85.71 & \second{84.37} & 82.27 & 78.93 & \second{71.52} & 67.70 & 70.87 & 67.60 \\
AMiD\,\venuecite{shin2026amid}{ICLR~2026} & 69.52 & 65.23 & 65.18 & 59.61 & 67.57 & 65.79 & 80.22 & 64.83 & 55.23 & 83.98 & 83.46 & 81.49 & 77.91 & 71.18 & 67.30 & 71.11 & 67.50 \\
CSD\,\venuecite{kim2026csd}{ICLR~2026} & 69.60 & 65.30 & 65.25 & 60.25 & 67.59 & 65.82 & 81.22 & 64.42 & 55.54 & \second{85.98} & 84.19 & \second{82.49} & 78.93 & 71.30 & \best{67.76} & 71.24 & 67.76 \\
AED\,\venuecite{li2026aed}{arXiv~2026} & 69.53 & 64.53 & 64.39 & 60.28 & 67.92 & 65.79 & 80.50 & 64.87 & 55.18 & 85.38 & \best{84.41} & \best{83.04} & 78.47 & 71.27 & 67.54 & 70.58 & 67.63 \\
Veto Raw\,\venuecite{jang2026veto}{ACL~Findings~2026} & 70.30 & 65.33 & 65.28 & 60.91 & 67.50 & 65.66 & 80.96 & 63.98 & 55.72 & \best{86.32} & 84.25 & 82.23 & 79.19 & 71.19 & \second{67.74} & 71.14 & 67.92 \\
\midrule
R$^2$-Guard\,\venuecite{kang2025r2guard}{ICLR~2025} & 70.32 & 65.30 & 64.94 & 61.04 & 68.19 & 65.49 & 80.97 & 65.55 & 55.56 & 85.70 & 83.10 & 79.92 & 78.99 & 71.32 & 66.81 & 71.73 & 67.77 \\
AND\,\venuecite{lightman2024verify}{ICLR~2024} / OR\,\venuecite{maron1997mil}{NIPS~1997} & \second{71.23} & 65.40 & 64.31 & \second{62.06} & \second{69.91} & \second{65.83} & \best{84.03} & \best{66.70} & \second{56.07} & 83.21 & 76.99 & 68.72 & 79.49 & 69.70 & 63.03 & 71.07 & 67.55 \\
\bip{} (Full, $\rho{=}1$) & \best{73.08} & \best{67.40} & \best{66.78} & \best{63.02} & \best{70.56} & \best{67.46} & \second{83.16} & \second{65.63} & \best{56.29} & 84.94 & 81.27 & 76.56 & \second{80.39} & 71.44 & 66.55 & \second{71.85} & \second{68.41} \\
\midrule
\oursrow \oursname & \best{73.08} & \best{67.40} & \best{66.78} & \best{63.02} & \best{70.56} & \best{67.46} & \second{83.16} & \second{65.63} & \best{56.29} & 85.96 & 83.01 & 79.44 & \best{80.73} & \best{72.01} & 67.51 & \best{72.03} & \best{68.85} \\
\bottomrule
\end{tabular*}

\caption{\tabletitle{Decision metrics at $0.5$ and Dev-selected thresholds $t^*$.} Three-task means omit HM unseen and follow Table~\ref{tab:primary} ranking.}
\label{tab:decisions}
\end{table*}

\section{Evaluating Hidden Reasoning Errors}
\label{app:decisions}
Supporting the hidden-error rejection results in Section~\ref{sec:hidden_errors}, this appendix formalizes within-source conditional AUROC to control for answer-correctness and dataset-source shortcuts (\ref{app:answer_control}), then details the paired bootstrap procedure used in Table~\ref{tab:conditional_tests} (\ref{app:pb_results}).

\begin{table*}[t]
\tabsetup\renewcommand{\arraystretch}{1.02}
\scriptsize\setlength{\tabcolsep}{1.1pt}%
\begin{tabular*}{\linewidth}{@{\extracolsep{\fill}}l l cccc cccc@{}}
\toprule
\multirow{2.3}{*}{\thead{$H/L$}} & \multirow{2.3}{*}{\thead{Comparison}} & \multicolumn{4}{c}{\thead{Within-source AUROC difference}} & \multicolumn{3}{c}{\thead{Stratified difference}} & \thead{Filtered}\\
\cmidrule(lr){3-6}\cmidrule(lr){7-9}\cmidrule(lr){10-10}
& & \thead{GSM8K} & \thead{MATH} & \thead{Olympiad} & \thead{Omni} & \thead{$\Delta$} & \thead{95\% CI} & \thead{$p_{\mathrm{Holm}}$} & \thead{$\Delta_{\mathrm{excl}}$} \\
\midrule
$128/128$ & Full $-$ Raw KD\,\venuecite{stanton2021does}{NeurIPS~2021} & $-1.53$ & $+1.88$ & $+2.05$ & $+1.26$ & $+1.58$ & $[+0.95,\,+2.24]$ & $0.0004$ & $+1.51$ \\
$128/128$ & Full $-$ Half & $-1.21$ & $+0.99$ & $+0.95$ & $+0.67$ & $+0.79$ & $[+0.42,\,+1.18]$ & $0.0004$ & $+0.75$ \\
\midrule
$512/512$ & Half $-$ Raw KD\,\venuecite{stanton2021does}{NeurIPS~2021} & $-1.95$ & $+0.82$ & $+1.08$ & $+0.66$ & $+0.78$ & $[+0.42,\,+1.16]$ & $0.0004$ & $+0.75$ \\
$512/512$ & Half $-$ Full & $-0.37$ & $-0.33$ & $-0.03$ & $+0.66$ & $+0.26$ & $[-0.21,\,+0.75]$ & $0.2965$ & $+0.31$ \\
\bottomrule
\end{tabular*}

\caption{\tabletitle{Conditional AUROC contrasts (points).} $\Delta$ weights sources by hidden-error counts; Holm adjusts only the four $\Delta$ tests; CIs are unadjusted.}
\label{tab:conditional_tests}
\end{table*}

\subsection{Within-Source Conditional AUROC}
\label{app:answer_control}
Because final-answer correctness alone ranks all 1,179 valid ProcessBench solutions above 1,700 wrong answers while tying them with 521 hidden errors, an answer-only oracle already achieves $(1{,}700+521/2)/2{,}221=88.27\%$ overall AUROC. Even within correct-answer solutions, hidden-error rates vary sharply across the four official subsets---$7/200$ on GSM8K \citep{cobbe2021gsm8k}, $94/500$ on MATH, $161/500$ on OlympiadBench \citep{he2024olympiad}, and $259/500$ on Omni-MATH \citep{gao2025omni}---allowing a subset-identity oracle to reach $70.94\%$ AUROC without inspecting any reasoning.

To eliminate both shortcuts simultaneously, let $A_s$ denote the AUROC within subset $s$ (ties counted as half) and $n_s^-$ its hidden-error count. Weighting by $n_s^-$ \citep{inacio2022roc} yields
\[
  A_{\mathrm{cond}}=\frac{1}{521}\sum_{s=1}^{4} n_s^- A_s.
\]
Similarly, $A_{\mathrm{excl}}$ excludes problems shared with training and recomputes source weights and AUROCs over the remaining 1,040 valid solutions and 485 hidden errors (replacing 521 with 485). Consequently, any scorer relying solely on final-answer correctness or source identity scores exactly $50.0$ under either metric. For thresholded evaluation in Table~\ref{tab:ablations}, each student's high-retention threshold $t_{90}$ is set to the 187th highest of its 207 valid Dev scores across subsets.

\subsection{Paired Bootstrap Testing}
\label{app:pb_results}
To test significance in Table~\ref{tab:conditional_tests}, we resample problems with replacement within each subset---pairing methods and seeds, recomputing subset weights, and averaging across seeds---discarding 14 single-class draws to retain 10,000 draws for percentile 95\% CIs and centered two-sided Holm-adjusted tests conditional on the fitted students. Consistent with Section~\ref{sec:hidden_errors}, \safeprox{} significantly outperforms Raw KD at both $128/128$ ($+1.58$ points) and $512/512$ ($+0.78$ points; $p_{\mathrm{Holm}}{=}0.0004$).

\end{document}